\documentclass[letterpaper]{article} 
\usepackage[preprint]{aaai2027}
\usepackage[hyphens]{url}  
\usepackage{graphicx} 
\newcommand{\repositorylink}[1]{%
  \leavevmode
  \pdfstartlink attr{/Border [0 0 0]} user {%
    /Subtype /Link /A << /S /URI /URI (\pdfescapestring{#1}) >>%
  }%
  \url{#1}\pdfendlink
}
\usepackage{natbib}  
\usepackage{caption} 
\usepackage{algorithm}
\usepackage{algorithmic}
\usepackage{multirow}

\usepackage{booktabs}   
\usepackage{amssymb}    
\usepackage{amsmath}
\usepackage{placeins}
\usepackage{flushend}

\newcommand{\method}{\textsc{ObjBridge}}
\usepackage{newfloat}
\usepackage{listings}
\DeclareCaptionStyle{ruled}{labelfont=normalfont,labelsep=colon,strut=off} 
\DeclareFloatingEnvironment[
  fileext=lst,
  listname={List of Listings},
  name=Listing,
  placement=tb,
]{listing}
\author{Tengjia Kang, Fanghui Sun, Jilong Zhang, He Hao, Ying Ma}
\affiliations{Harbin Institute of Technology}

\title{ObjBridge: Bridging Object-Level Language–3D Models to Text-to-Scene Retrieval}

\begin{document}
\raggedbottom

\maketitle
\pagestyle{plain}
\thispagestyle{plain}

\begin{abstract}
We describe \method{}, a training-free framework designed to bridge
object-level language--3D models to text-to-3D scene retrieval (T3SR).
Although pretrained language--3D models provide strong text--object
correspondence, directly applying them to scene retrieval is nontrivial
because their object-centric representations operate at a different
granularity from scene-level retrieval and cannot capture holistic scene
relevance alone.
Existing T3SR methods mainly rely on global text--scene matching, leaving
fine-grained object evidence only implicitly represented.
To bridge this gap, we introduce an object-to-scene evidence lifting
mechanism that transforms the strongest language--object correspondences
from complementary context-preserving and target-focused query views into
scene-level relevance.
The resulting localized evidence is then integrated with holistic global
retrieval scores over the complete gallery, enabling object-centric
foundation-model knowledge to refine scene retrieval without retraining.
With seven global retrievers and two text encoders, \method{} improves
Rsum in all 56 reported settings, raising the macro average from 66.37
to 84.56. Object-level foundation-model features provide complementary
evidence across the evaluated retrievers.
The code is available at \repositorylink{https://github.com/Tengjia-Kang/ObjBridge}.
\end{abstract}

\section{Introduction}
\label{sec:introduction}

Natural language provides an intuitive interface for searching and
interacting with complex 3D environments.
Recent advances in embodied intelligence increasingly rely on
language--3D correspondence to connect high-level user intent with
scene perception, reasoning, and interaction
\cite{zhu2023vista,jia2024sceneverse,zhen2024vla,huang2024leo}.
Beyond understanding a given environment, an embodied system may also
need to identify the scene that best matches a linguistic description
from a collection of candidates.
This motivates text-to-3D scene retrieval (T3SR), where a textual query
is used to rank a gallery of 3D scenes according to semantic relevance
\cite{chen2024where,roma,feng2025interactive}.

Existing T3SR methods primarily rely on global text--scene matching.
By compressing a textual description and an entire 3D environment into
compact representations, these methods efficiently capture holistic
properties such as room semantics, scene layout, object co-occurrence,
and contextual compatibility.
However, the evidence that distinguishes semantically similar scenes is
often localized.
For example, given the description
``the small wooden chair beside the table,''
several scenes may share similar layouts and contain the same object
categories, while only one contains an object instance that strongly
supports the described target.
Such evidence is encoded only implicitly by a global scene
representation.

Recent progress in 3D perception and pretrained language--3D foundation
models (FMs) offers a complementary source of information.
Modern 3D perception systems can expose individual object instances from
complex environments
\cite{kolodiazhnyi2024oneformer3d,
takmaz2023openmask3d,nguyen2024open3dis},
while language--3D FMs provide strong correspondence between textual
descriptions and object-level 3D content.

A straightforward use of object-level representations is nevertheless
insufficient for T3SR.
First, there is an \emph{object-to-scene representation gap}.
Pretrained language--3D models estimate compatibility between text and
individual objects, whereas retrieval requires one relevance score for
each complete scene.
Object-level correspondence therefore needs to be transformed into
scene-level evidence rather than used as a standalone replacement for
global scene retrieval.
Second, object matching introduces a
\emph{language-to-object granularity gap}.
A complete scene description preserves target attributes, reference
objects, relations, and broader context, whereas a target-focused
description is more directly aligned with individual-object semantics
but removes part of this information.
Thus, neither linguistic view should be assumed to provide universally
better object evidence.

In this paper, we propose \method{}, a training-free retrieval bridge
designed to adapt object-level language--3D evidence to T3SR.
Unlike approaches that retrain or modify a pretrained model,
\method{} leaves both the existing global scene retrieval model and the language--3D
model frozen and instead adapts the \emph{evidence} produced by them.
For each gallery scene, object proposals are extracted and encoded once
to construct a reusable object representation bank.
Given a query, \method{} uses two complementary linguistic views:
a \emph{context-preserving view} containing the complete description and
a \emph{target-focused view} emphasizing object-specific semantics.
Both views independently query the same object bank in the pretrained
language--3D representation space.

The resulting query--object correspondences are then lifted to scene
relevance.
For each linguistic view, \method{} retains the strongest supporting
object within a scene, yielding an object-derived scene score.
The two lifted scores are combined into balanced object-level evidence,
which is finally integrated with the holistic relevance produced by the
original global scene retrieval model.
In this way, global and object-level representations play complementary
roles: the global scene retrieval branch captures overall scene compatibility, while the
object branch exposes explicit localized support that is otherwise only
implicitly represented.

This design is lightweight: gallery-side object proposals and 3D
features are precomputed and cached, all pretrained components remain
frozen. Online inference performs target generation, dual-view
text encoding, query--object matching, evidence lifting,
and score fusion over the full gallery.

Experiments across four T3SR benchmarks, seven retrieval architectures, and two text encoders demonstrate consistent improvements and broad generality.
Further analyses confirm the complementarity of global and object-level
evidence, the benefit of dual-view matching, and the transferability of
the bridge across different language--3D representations.

\noindent\textbf{Our contributions are summarized as follows:}
\begin{itemize}

    \item We formulate the use of object-centric language--3D
    representations for T3SR as an evidence adaptation problem and
    identify two central challenges: converting object-level
    correspondence into scene-level relevance and reconciling the
    linguistic granularity mismatch between scene descriptions and
    individual-object representations.

    \item We propose \method{}, a training-free retrieval bridge that
    constructs complementary object evidence from context-preserving and
    target-focused language, lifts query--object correspondence to
    scene-level relevance, and integrates it with holistic global scene
    retrieval over the complete gallery without modifying any pretrained
    component.

    \item We conduct extensive controlled experiments across four
    benchmarks, multiple global scene retrieval methods, text encoders, and
    language--3D representations, demonstrating broad retrieval
    improvements and systematically validating global--local
    complementarity, dual-view object evidence, object-to-scene lifting,
    and backbone generality.

\end{itemize}

\section{Related Work}
\label{sec:related_work}

\subsection{Cross-modal Retrieval}

Cross-modal retrieval learns comparable representations for samples
from heterogeneous modalities.
Early visual--semantic embedding methods emphasize efficient global
matching: VSE++ improves a joint embedding with hard negatives, while
VSE$\infty$ learns how to pool visual content into a globally comparable
representation \cite{vsepp,vseinfty}.
Subsequent methods expose finer correspondence within the matching
architecture.
CHAN performs hard alignment between local visual and textual features,
and SGRAF reasons over and filters local alignments before estimating
cross-modal similarity \cite{chan,diao2021sgraf}.
ESA aggregates interactions in an external space, whereas RCL and CRCL
address unreliable correspondence through robust learning from partially
mismatched pairs and self-refining complementary supervision,
respectively \cite{esa,rcl,crcl}.
Coarse-to-fine systems such as ALBEF further retrieve with a
dual-encoder similarity and rerank selected candidates using a
cross-modal matching model \cite{li2021albef}.

Although these approaches span global embedding, fine-grained
interaction, structure-aware reasoning, and robust refinement, their
matching mechanisms are learned as part of a task-specific retriever.
Transferring the resulting fine-grained capability therefore generally
requires adopting or training the corresponding architecture.
In contrast, we ask whether localized evidence from a pretrained
language--3D model can be introduced after retrieval.
\method{} keeps the underlying global scene retrieval model frozen and uses the same
object-level bridge to refine heterogeneous global scene retrieval models without
joint training.

\subsection{Text-to-3D Scene Retrieval and 3D Vision--Language Learning}

ScanNet provides large-scale reconstructed indoor environments and has
supported a broad range of language-grounded 3D tasks
\cite{dai2017scannet}.
ScanRefer and ReferIt3D study referring-object localization and
identification in cluttered scenes
\cite{chen2020scanrefer,achlioptas2020referit3d}, while Scan2Cap
generates object-centric descriptions conditioned on surrounding 3D
context \cite{chen2021scan2cap}.
Large-scale scene--language pretraining has further improved grounding,
question answering, and general scene understanding through models such
as 3D-VisTA and SceneVerse
\cite{zhu2023vista,jia2024sceneverse}.
These lines establish rich object- and scene-level language
understanding, but their primary objective is not to rank an entire
gallery of scenes from a textual query.

Text-to-3D scene retrieval (T3SR) instead requires identifying the
correct complete scene from a gallery.
Chen et al.~\cite{chen2024where} learn language--scene-graph
embeddings for retrieval across disjoint environments.
RoMa~\cite{roma} formalizes point-cloud--text matching with dedicated
benchmarks and a task-trained retrieval baseline combining global and
local perception.
IDeaL~\cite{feng2025interactive} considers a complementary interactive
setting, where successive question--answer rounds enrich an initially
incomplete query to refine the scene ranking.

Existing T3SR studies therefore improve the representation and
interaction mechanisms within a global scene retrieval model.
\method{} addresses a different deployment question.
It retains the original single query, scores every scene in the gallery,
and leaves the trained global scene retrieval model unchanged.
Object-level similarities from an independently pretrained
language--3D model serve only as complementary evidence for reranking.
This decoupling allows one bridge to be applied across global scene retrieval models rather
than introducing a new model-specific training objective or an
interactive query protocol.

\subsection{Language--3D Foundation Models and Object-Centric Representation}

CLIP-style vision--language pretraining has encouraged transferable 3D
representations aligned with natural-language semantics
\cite{radford2021clip}.
ULIP transfers image--text knowledge to point clouds through a unified
multimodal space, and ULIP-2 scales this strategy with automatically
constructed multimodal supervision \cite{xue2023ulip,ulip2}.
OpenShape expands open-world 3D shape representation learning with
large-scale multimodal data, while Uni3D develops a scalable unified 3D
encoder aligned with image and text representations
\cite{openshape,uni3d}.
Together, these language--3D foundation models provide transferable
text--object correspondence without task-specific retraining.

Their representations, however, are primarily developed for individual
3D objects or shapes rather than retrieval among cluttered indoor
scenes.
A scene contains many objects, and only a small subset may directly
support a given description.
Consequently, object-level similarity neither determines how local
responses should become one scene relevance score nor specifies how
that score should interact with holistic retrieval evidence.
This object-to-scene evidence-lifting problem remains distinct from
learning the underlying foundation representation.

Advances in 3D instance segmentation provide a practical interface
between these two levels.
Mask3D and OneFormer3D decompose point-cloud scenes into predicted
instances that can be encoded and queried independently
\cite{schult2023mask3d,kolodiazhnyi2024oneformer3d}.
We do not study instance segmentation itself; the proposal generator
and language--3D encoder remain frozen.
\method{} instead converts pretrained object similarities into
scene-level evidence and combines them with the score of a frozen
global scene retrieval model, thereby bridging object-centric foundation models to
full-gallery T3SR.

\section{Method}
\label{sec:method}

We describe \method{}, a training-free bridge that exposes object-level
language--3D evidence and adapts it to scene-level T3SR.
Our motivation is that an existing global scene retrieval model and an object-centric
language--3D model encode complementary information:
the former models holistic text--scene compatibility, whereas the latter
provides explicit correspondence between language and localized 3D
content.
Rather than retraining either model, \method{} constructs a lightweight
retrieval-side bridge between these two forms of evidence.

\subsection{Overview}
\label{sec:overview}

Let $\mathcal{Q}=\{q_i\}_{i=1}^{n_q}$ denote textual queries and
$\mathcal{S}=\{s_j\}_{j=1}^{n_s}$ a gallery of 3D scenes.
An existing frozen global scene retrieval model $f_{\mathrm g}$ assigns a relevance
score to every scene:
\begin{equation}
S_{\mathrm g}(q_i,s_j)
=
f_{\mathrm g}(q_i,s_j),
\qquad
s_j\in\mathcal{S}.
\label{eq:global-score}
\end{equation}

Instead of replacing this holistic relevance, our goal is to augment it
with object-derived evidence.
For every scene, we construct an object relevance score
$S_{\mathrm{obj}}(q_i,s_j)$ from a frozen language--3D model and obtain
the final score as
\begin{equation}
\begin{aligned}
S_{\mathrm{final}}(q_i,s_j)
&=(1-\alpha)S_{\mathrm g}(q_i,s_j)
\\
&\quad+\alpha S_{\mathrm{obj}}(q_i,s_j),
\end{aligned}
\label{eq:overall-score}
\end{equation}
where $\alpha$ balances global and object-level evidence.

\begin{figure*}[t]
    \centering
    \includegraphics[width=\textwidth]{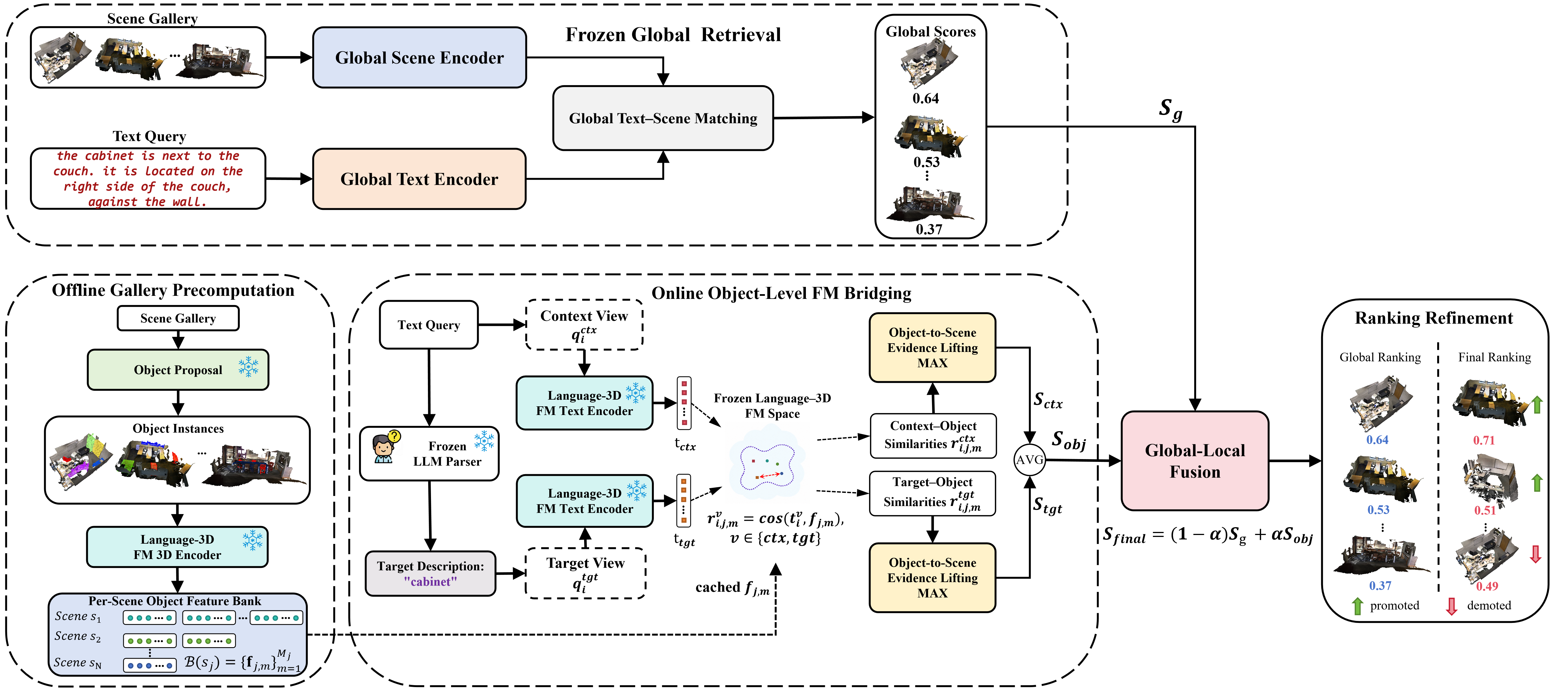}
    \caption{
    Pipeline of \method{}.
    The frozen global scene retriever first produces holistic text--scene
    scores $S_{\mathrm g}$ over the complete gallery.
    Offline, each gallery scene is decomposed into object proposals, which
    are encoded by a frozen language--3D foundation model (FM) to construct
    a reusable per-scene object feature bank.
    Online, the original query and an LLM-derived target-focused view are
    encoded in the shared language--3D FM space and independently matched
    against the cached object features.
    Max lifting converts the two object-level similarity streams into
    scene-level scores $S_{\mathrm{ctx}}$ and $S_{\mathrm{tgt}}$, which are
    averaged to obtain $S_{\mathrm{obj}}$.
    Finally, $S_{\mathrm{obj}}$ is directly fused with the raw global score
    $S_{\mathrm g}$ to refine the full-gallery ranking without retraining
    any pretrained component or applying score normalization.
    }
    \label{fig:r3bridge-overview}
\end{figure*}

As illustrated in Fig.~\ref{fig:r3bridge-overview},
\method{} adapts object-centric foundation-model evidence through three
operations: expose, lift, and integrate.
First, object proposals are encoded once offline into a per-scene object
feature bank, exposing localized evidence that can be queried through
context-preserving and target-focused language views.
Second, the strongest language--object correspondence under each view is
lifted to scene level, and the two view-specific scores are averaged to form
$S_{\mathrm{obj}}$.
Third, this object evidence is directly integrated with the raw score
$S_{\mathrm g}$ from a frozen global scene retrieval model to refine the
full-gallery ranking.
All pretrained components remain frozen, and gallery-side object
processing is performed only once offline.

\subsection{Exposing Object-Level Foundation-Model Evidence}
\label{sec:object-evidence}

The first component of \method{} exposes localized semantic evidence that
is difficult to access explicitly from a global scene representation.
This requires both a reusable per-scene object feature bank and a
dual-view language interface suitable for querying individual objects.

\paragraph{Offline per-scene object feature bank.}
For each gallery scene $s_j$, a frozen object proposal generator
$P_{\mathrm{inst}}$ produces a set of potential object instances,
\begin{equation}
\mathcal{O}_j
=
P_{\mathrm{inst}}(s_j)
=
\{o_{j,m}\}_{m=1}^{M_j},
\label{eq:object-proposals}
\end{equation}
where $M_j$ denotes the number of proposals in the scene.
These proposals are used as carriers of localized evidence and are not
required to form a perfect semantic decomposition of the scene.

Let $E_{\mathrm{3D}}$ denote the 3D encoder of a pretrained
language--3D representation model.
Each object is encoded as
\begin{equation}
\mathbf f_{j,m}
=
\frac{
E_{\mathrm{3D}}(o_{j,m})
}{
\|E_{\mathrm{3D}}(o_{j,m})\|_2
}.
\label{eq:object-embedding}
\end{equation}

The per-scene object feature bank is therefore
\begin{equation}
\mathcal{B}(s_j)
=
\{\mathbf f_{j,m}\}_{m=1}^{M_j}.
\label{eq:object-bank}
\end{equation}
Because the gallery is fixed, proposal generation and 3D encoding are
performed once offline and the resulting feature bank is reused across
queries.
The proposal generator and language-aligned encoder are treated as
replaceable frozen components; their concrete instantiations are specified
in Sec.~\ref{sec:experimental-setup}.

\paragraph{Dual-view query construction.}
A complete scene description and an individual object do not necessarily
operate at the same semantic granularity.
The complete query contains object attributes as well as anchors,
relations, and broader context.
Removing all such context, however, may also discard useful retrieval
evidence.
We therefore query the object bank from two complementary linguistic
views.

The context-preserving view directly uses the original query:
\begin{equation}
q_i^{\mathrm{ctx}}
=
q_i.
\label{eq:context-query}
\end{equation}

The target-focused view is constructed by a frozen LLM parser
$F_{\mathrm L}$ using a target-focused transformation:
\begin{equation}
q_i^{\mathrm{tgt}}
=
F_{\mathrm L}(q_i),
\label{eq:target-query}
\end{equation}
where $q_i^{\mathrm{tgt}}$ emphasizes the target entity and its
object-specific attributes.
For example,
``the small wooden chair beside the table''
may be represented as
``small wooden chair''
in the target-focused view.

Importantly, the target-focused view is not treated as a purified or
universally superior version of the query.
The two descriptions instead provide complementary interfaces to the
same object-centric representation space.

\paragraph{Correspondence in the shared language--3D FM space.}
Let $E_{\mathrm{text}}$ denote the text encoder paired with
$E_{\mathrm{3D}}$.
For each view
$v\in\{\mathrm{ctx},\mathrm{tgt}\}$,
we compute
\begin{equation}
\mathbf t_i^v
=
\frac{
E_{\mathrm{text}}(q_i^v)
}{
\|E_{\mathrm{text}}(q_i^v)\|_2
}.
\label{eq:text-embedding}
\end{equation}

Because both embeddings are $\ell_2$ normalized, the compatibility between
language view $v$ and object $o_{j,m}$ is their cosine similarity:
\begin{equation}
r_{i,j,m}^{v}
=
\cos(\mathbf t_i^v,\mathbf f_{j,m})
=
(\mathbf t_i^v)^{\top}\mathbf f_{j,m}.
\label{eq:object-similarity}
\end{equation}

These scores expose explicit query--object correspondence without
modifying the pretrained language--3D model.

\subsection{Object-to-Scene Evidence Lifting}
\label{sec:object-to-scene}

The correspondence in Eq.~\ref{eq:object-similarity} is defined at the
object level, whereas T3SR requires one relevance score for an entire
scene.
We therefore introduce an object-to-scene evidence lifting operation.

For each linguistic view $v$, the scene-level evidence is defined by
the strongest supporting object:
\begin{equation}
S_v(q_i,s_j)
=
\begin{cases}
\displaystyle
\max_{1\le m\le M_j}
r_{i,j,m}^{v},
&
M_j>0,
\\[2mm]
-1,
&
M_j=0.
\end{cases}
\label{eq:scene-evidence}
\end{equation}

The maximum operator gives the lifting an existential interpretation:
a scene is strongly supported if it contains at least one object that
matches the linguistic evidence.
This is well suited to T3SR, where the evidence distinguishing otherwise
similar environments may be concentrated in a single target instance.
Averaging all proposals instead mixes this evidence with unrelated,
fragmented, or duplicated objects.

The two linguistic views produce
$S_{\mathrm{ctx}}$ and $S_{\mathrm{tgt}}$.
Rather than predicting which view should dominate for each query, the main
method uses their fixed balanced average:
\begin{equation}
S_{\mathrm{obj}}(q_i,s_j)
=
\frac{1}{2}
\left[
S_{\mathrm{ctx}}(q_i,s_j)
+
S_{\mathrm{tgt}}(q_i,s_j)
\right].
\label{eq:balanced-object-score}
\end{equation}

This design introduces neither a learned selector nor a
query-dependent gate.
It simply preserves complementary support from the two linguistic
interfaces.
The lifting operator and the view combination are analyzed empirically
in Sec.~\ref{sec:experiments}.

\subsection{Global--Local Fusion and Ranking Refinement}
\label{sec:global-local}

Object evidence alone cannot represent all properties of a complete
scene.
Conversely, a global scene representation may not explicitly expose the
localized object evidence required to distinguish closely related
environments.
We therefore retain both sources and directly integrate their raw
relevance scores.

\begin{equation}
\begin{aligned}
S_{\mathrm{final}}(q_i,s_j)
&=(1-\alpha)S_{\mathrm g}(q_i,s_j) \\
&\quad+\frac{\alpha}{2}
\left[S_{\mathrm{ctx}}(q_i,s_j)+S_{\mathrm{tgt}}(q_i,s_j)\right].
\end{aligned}
\label{eq:final-score}
\end{equation}

The global and object scores are fused directly in their raw score
spaces, without score normalization or a learned calibration module.
For each dataset--retriever--encoder setting, $\alpha$ is selected on
the validation set and then fixed for test evaluation.

Unlike candidate-based reranking, Eq.~\ref{eq:final-score} is evaluated
over the complete gallery, allowing object evidence to refine the score
of every scene rather than being bounded by an initial candidate set.
With gallery-side object features cached, online processing includes
target generation, dual-view text encoding, object matching, evidence
lifting, and score fusion.

Overall, \method{} adapts object-centric pretrained knowledge to T3SR at
the level of retrieval evidence.
It exposes localized language--object correspondence, converts it into
scene relevance, and integrates the resulting evidence with an existing
global scene retrieval model while leaving all pretrained models unchanged.

\section{Experiments}
\label{sec:experiments}

\subsection{Experimental Setup}
\label{sec:experimental-setup}

\paragraph{Datasets and retrieval protocol.}
We evaluate \method{} on ScanRefer~\cite{chen2020scanrefer},
Nr3D and Sr3D~\cite{achlioptas2020referit3d}, and
SceneDepict-3D2T~\cite{roma}.
Following RoMa~\cite{roma}, each dataset is formulated as text-to-3D
scene retrieval, where a textual query retrieves its corresponding scene
from the gallery.
We use scene-disjoint $7{:}1{:}2$ retrieval splits. For the OneFormer3D and Mask3D proposal models, all retrieval validation scenes fall within the upstream segmentation training split, and all retrieval test scenes fall within the separate segmentation validation split. Split statistics are provided in Appendix~\ref{app:splits}.

\paragraph{Baselines and evaluation metrics.}
We evaluate \method{} with seven global scene retrievers:
VSE$++$~\cite{vsepp}, VSE$\infty$~\cite{vseinfty},
CHAN~\cite{chan}, RCL-SGRAF~\cite{rcl}, ESA~\cite{esa},
CRCL~\cite{crcl}, and RoMa~\cite{roma}.
Following RoMa~\cite{roma}, Bi-GRU~\cite{bigru} and
BERT~\cite{bert} text encoders are used whenever supported.
All baselines are re-trained from their official implementations under
the same setting, after which their full-gallery scores are frozen and
used by \method{} without modifying or jointly training the global
retriever. All retrieval methods use identical splits, queries,
and galleries.
Following standard retrieval protocols
\cite{lee2018scan,huang2021learning}, we report R@1, R@5, R@10,
Rsum, and MRR, with higher values indicating better performance.

\paragraph{Implementation and evaluation details.}
Unless otherwise specified, we use OneFormer3D
\cite{kolodiazhnyi2024oneformer3d} for object proposal generation and
OpenShape~\cite{openshape} as the language--3D model, with all pretrained
components kept frozen.
We retain proposals with confidence $\geq 0.8$ and at least 200 points,
capped at 200 proposals per scene.
Each proposal is represented by 10,000 XYZRGB points and encoded with the
OpenShape PointBERT--ViT-bigG-14 RGB model into a 1280-dimensional feature.
The target-focused view is produced by Qwen2.5-7B-Instruct~\cite{yang2024qwen25}, whereas the
context view uses the original query.
For both views, query--object similarities are lifted using MAX and
combined by the fixed balanced average in
Eq.~\ref{eq:balanced-object-score}.
Gallery-side proposals and object features are precomputed and cached.

No candidate truncation is used, and every scene in the validation and
test galleries is scored.
For each dataset--retriever--encoder configuration, $\alpha$ is selected
on the validation set by grid search over $[0,1]$ with a step size of
$0.01$, using Rsum as the selection criterion, and is then fixed for test
evaluation.
All other settings and cached features are fixed before testing.
Appendices~\ref{app:implementation} and~\ref{app:efficiency} provide implementation and efficiency details.

\subsection{Results}
\label{sec:results}

\begin{table*}[t]
\centering
\caption{Plug-and-play comparison of each frozen global scene retrieval method with fixed dual-view \method{}. The gallery contains every scene in the corresponding split. For every cell, $\alpha$ is selected by validation Rsum and frozen for test; fusion is raw.}
\label{tab:main-rq1}
\resizebox{\textwidth}{!}{%
\begin{tabular}{@{}l|ccccc|ccccc|ccccc|ccccc@{}}
\toprule
\multirow{2}{*}{Method} & \multicolumn{5}{c|}{ScanRefer} & \multicolumn{5}{c|}{Nr3D} & \multicolumn{5}{c|}{Sr3D} & \multicolumn{5}{c}{SceneDepict-3D2T}
\\
\cmidrule(lr){2-6}\cmidrule(lr){7-11}\cmidrule(lr){12-16}\cmidrule(lr){17-21}
& R@1 & R@5 & R@10 & Rsum & MRR & R@1 & R@5 & R@10 & Rsum & MRR & R@1 & R@5 & R@10 & Rsum & MRR & R@1 & R@5 & R@10 & Rsum & MRR\\
\midrule
\multicolumn{21}{@{}l}{\textbf{Bi-GRU}}\\
VSE$++$ & 3.05 & 13.05 & 21.70 & 37.80 & 0.0980 & 2.91 & 11.56 & 20.92 & 35.39 & 0.0937 & 5.86 & 21.72 & 36.98 & 64.57 & 0.1581 & 1.77 & 9.57 & 18.16 & 29.50 & 0.0755\\
\quad $+$ \method{} & \textbf{6.74} & \textbf{23.83} & \textbf{35.74} & \textbf{66.31} & \textbf{0.1636} & \textbf{6.81} & \textbf{23.55} & \textbf{34.68} & \textbf{65.04} & \textbf{0.1632} & \textbf{5.95} & \textbf{24.31} & \textbf{40.43} & \textbf{70.69} & \textbf{0.1659} & \textbf{8.30} & \textbf{23.76} & \textbf{36.38} & \textbf{68.44} & \textbf{0.1772}\\
\addlinespace[1pt]
VSE$\infty$ & 4.26 & 15.60 & 29.01 & 48.87 & 0.1188 & 0.71 & 3.55 & 7.09 & 11.35 & 0.0392 & 0.86 & 4.31 & 8.62 & 13.79 & 0.0466 & 16.52 & 47.38 & 62.77 & 126.67 & 0.3096\\
\quad $+$ \method{} & \textbf{8.87} & \textbf{26.03} & \textbf{39.08} & \textbf{73.97} & \textbf{0.1878} & \textbf{5.60} & \textbf{21.21} & \textbf{31.63} & \textbf{58.44} & \textbf{0.1446} & \textbf{2.84} & \textbf{10.95} & \textbf{20.17} & \textbf{33.97} & \textbf{0.0907} & \textbf{19.43} & \textbf{49.65} & \textbf{65.67} & \textbf{134.75} & \textbf{0.3390}\\
\addlinespace[1pt]
CHAN & 3.33 & 13.76 & 25.39 & 42.48 & 0.1058 & 0.99 & 5.67 & 12.20 & 18.87 & 0.0551 & 5.52 & 19.74 & 32.59 & 57.84 & 0.1474 & 5.39 & 23.33 & 38.79 & 67.52 & 0.1563\\
\quad $+$ \method{} & \textbf{7.38} & \textbf{24.18} & \textbf{37.38} & \textbf{68.94} & \textbf{0.1703} & \textbf{5.04} & \textbf{20.85} & \textbf{31.77} & \textbf{57.66} & \textbf{0.1404} & \textbf{5.60} & \textbf{20.78} & \textbf{35.34} & \textbf{61.72} & \textbf{0.1502} & \textbf{11.70} & \textbf{34.33} & \textbf{49.15} & \textbf{95.18} & \textbf{0.2373}\\
\addlinespace[1pt]
ESA & 5.82 & 22.13 & 34.96 & 62.91 & 0.1504 & 3.76 & 14.96 & 24.40 & 43.12 & 0.1100 & 4.22 & 14.66 & 29.40 & 48.28 & 0.1204 & 16.17 & 46.03 & 63.26 & 125.46 & 0.3035\\
\quad $+$ \method{} & \textbf{9.01} & \textbf{29.93} & \textbf{42.77} & \textbf{81.70} & \textbf{0.1988} & \textbf{6.81} & \textbf{23.76} & \textbf{36.67} & \textbf{67.23} & \textbf{0.1655} & \textbf{4.74} & \textbf{18.36} & \textbf{33.53} & \textbf{56.64} & \textbf{0.1356} & \textbf{19.79} & \textbf{49.86} & \textbf{65.11} & \textbf{134.75} & \textbf{0.3406}\\
\addlinespace[1pt]
RCL-SGRAF & 5.04 & 19.01 & 32.34 & 56.38 & 0.1414 & 2.84 & 12.34 & 22.77 & 37.94 & 0.0995 & 5.86 & 19.83 & 34.91 & 60.60 & 0.1462 & 7.30 & 30.43 & 47.66 & 85.39 & 0.1988\\
\quad $+$ \method{} & \textbf{9.72} & \textbf{27.38} & \textbf{42.84} & \textbf{79.93} & \textbf{0.1991} & \textbf{7.16} & \textbf{24.11} & \textbf{36.74} & \textbf{68.01} & \textbf{0.1685} & \textbf{6.03} & \textbf{24.40} & \textbf{38.97} & \textbf{69.40} & \textbf{0.1595} & \textbf{12.77} & \textbf{38.79} & \textbf{55.96} & \textbf{107.52} & \textbf{0.2599}\\
\addlinespace[1pt]
CRCL & 6.74 & 26.17 & 41.42 & 74.33 & 0.1746 & 4.33 & 15.82 & 26.24 & 46.38 & 0.1196 & \textbf{6.55} & 22.33 & 36.03 & 64.91 & 0.1630 & 17.59 & 45.60 & 62.20 & 125.39 & 0.3125\\
\quad $+$ \method{} & \textbf{10.99} & \textbf{32.55} & \textbf{46.74} & \textbf{90.28} & \textbf{0.2254} & \textbf{6.52} & \textbf{24.75} & \textbf{38.94} & \textbf{70.21} & \textbf{0.1692} & 5.95 & \textbf{25.69} & \textbf{41.12} & \textbf{72.76} & \textbf{0.1688} & \textbf{18.09} & \textbf{46.81} & \textbf{63.97} & \textbf{128.87} & \textbf{0.3174}\\
\addlinespace[1pt]
RoMa & 8.58 & 30.07 & 43.69 & 82.34 & 0.1973 & 5.82 & 20.28 & 31.21 & 57.30 & 0.1417 & 7.50 & 25.60 & 40.43 & 73.53 & 0.1770 & 25.82 & 57.52 & 72.20 & 155.53 & 0.4075\\
\quad $+$ \method{} & \textbf{10.99} & \textbf{33.48} & \textbf{49.08} & \textbf{93.55} & \textbf{0.2306} & \textbf{7.16} & \textbf{27.45} & \textbf{41.35} & \textbf{75.96} & \textbf{0.1797} & \textbf{8.45} & \textbf{27.41} & \textbf{44.31} & \textbf{80.17} & \textbf{0.1893} & \textbf{26.88} & \textbf{59.08} & \textbf{73.26} & \textbf{159.22} & \textbf{0.4170}\\
\addlinespace[1pt]
\midrule
\multicolumn{21}{@{}l}{\textbf{BERT}}\\
VSE$++$ & 2.06 & 10.07 & 18.72 & 30.85 & 0.0811 & 0.71 & 3.55 & 7.59 & 11.84 & 0.0393 & 1.38 & 8.88 & 12.59 & 22.84 & 0.0687 & 9.72 & 34.26 & 53.26 & 97.23 & 0.2245\\
\quad $+$ \method{} & \textbf{6.67} & \textbf{23.19} & \textbf{35.04} & \textbf{64.89} & \textbf{0.1598} & \textbf{5.04} & \textbf{18.79} & \textbf{31.13} & \textbf{54.96} & \textbf{0.1332} & \textbf{2.84} & \textbf{13.71} & \textbf{22.67} & \textbf{39.22} & \textbf{0.0983} & \textbf{14.75} & \textbf{43.12} & \textbf{58.16} & \textbf{116.03} & \textbf{0.2834}\\
\addlinespace[1pt]
VSE$\infty$ & 9.01 & 30.21 & 42.34 & 81.56 & 0.1991 & 4.89 & 20.78 & 33.62 & 59.29 & 0.1420 & \textbf{7.76} & 23.02 & 36.81 & 67.59 & 0.1689 & 19.57 & 52.06 & 67.87 & 139.50 & 0.3474\\
\quad $+$ \method{} & \textbf{11.49} & \textbf{34.75} & \textbf{49.01} & \textbf{95.25} & \textbf{0.2368} & \textbf{7.87} & \textbf{27.80} & \textbf{41.77} & \textbf{77.45} & \textbf{0.1842} & 7.67 & \textbf{24.14} & \textbf{40.09} & \textbf{71.90} & \textbf{0.1753} & \textbf{21.77} & \textbf{54.68} & \textbf{71.13} & \textbf{147.59} & \textbf{0.3714}\\
\addlinespace[1pt]
CHAN & 6.17 & 23.55 & 37.02 & 66.74 & 0.1621 & 3.33 & 16.24 & 27.09 & 46.67 & 0.1138 & \textbf{5.09} & \textbf{20.00} & 30.52 & 55.60 & \textbf{0.1376} & 10.78 & 35.04 & 49.72 & 95.53 & 0.2361\\
\quad $+$ \method{} & \textbf{9.50} & \textbf{30.07} & \textbf{44.54} & \textbf{84.11} & \textbf{0.2095} & \textbf{6.67} & \textbf{24.33} & \textbf{38.37} & \textbf{69.36} & \textbf{0.1664} & 3.19 & 19.91 & \textbf{34.40} & \textbf{57.50} & 0.1291 & \textbf{14.82} & \textbf{40.71} & \textbf{56.67} & \textbf{112.20} & \textbf{0.2784}\\
\addlinespace[1pt]
ESA & 3.12 & 17.16 & 29.86 & 50.14 & 0.1148 & 0.71 & 3.55 & 6.81 & 11.06 & 0.0394 & 0.86 & 4.31 & 8.71 & 13.88 & 0.0461 & 19.65 & 52.41 & 69.93 & 141.99 & 0.3523\\
\quad $+$ \method{} & \textbf{5.96} & \textbf{24.11} & \textbf{38.44} & \textbf{68.51} & \textbf{0.1621} & \textbf{5.60} & \textbf{21.28} & \textbf{31.77} & \textbf{58.65} & \textbf{0.1449} & \textbf{2.76} & \textbf{10.95} & \textbf{20.26} & \textbf{33.97} & \textbf{0.0901} & \textbf{22.84} & \textbf{54.82} & \textbf{72.06} & \textbf{149.72} & \textbf{0.3830}\\
\addlinespace[1pt]
RCL-SGRAF & 4.75 & 21.28 & 36.88 & 62.91 & 0.1498 & 3.19 & 16.45 & 27.52 & 47.16 & 0.1144 & \textbf{4.83} & 19.48 & 34.14 & 58.45 & 0.1395 & 8.79 & 33.40 & 49.50 & 91.70 & 0.2153\\
\quad $+$ \method{} & \textbf{9.36} & \textbf{30.00} & \textbf{47.94} & \textbf{87.30} & \textbf{0.2078} & \textbf{6.74} & \textbf{25.39} & \textbf{39.72} & \textbf{71.84} & \textbf{0.1732} & 4.74 & \textbf{22.50} & \textbf{38.02} & \textbf{65.26} & \textbf{0.1496} & \textbf{13.33} & \textbf{40.50} & \textbf{58.23} & \textbf{112.06} & \textbf{0.2712}\\
\addlinespace[1pt]
CRCL & 4.96 & 17.87 & 32.84 & 55.67 & 0.1399 & 3.76 & 18.37 & 31.28 & 53.40 & 0.1272 & \textbf{5.60} & 22.59 & 35.52 & 63.71 & 0.1569 & 11.99 & 37.16 & 53.97 & 103.12 & 0.2536\\
\quad $+$ \method{} & \textbf{8.94} & \textbf{28.23} & \textbf{42.91} & \textbf{80.07} & \textbf{0.1975} & \textbf{8.16} & \textbf{26.17} & \textbf{39.08} & \textbf{73.40} & \textbf{0.1831} & 5.26 & \textbf{23.97} & \textbf{41.38} & \textbf{70.60} & \textbf{0.1588} & \textbf{16.10} & \textbf{42.27} & \textbf{58.87} & \textbf{117.23} & \textbf{0.2935}\\
\addlinespace[1pt]
RoMa & 10.99 & 36.95 & 54.26 & 102.20 & 0.2427 & 5.82 & 25.32 & 41.35 & 72.48 & 0.1641 & \textbf{9.57} & 28.79 & 44.57 & 82.93 & \textbf{0.2010} & 28.23 & 67.59 & 80.57 & 176.38 & 0.4549\\
\quad $+$ \method{} & \textbf{13.19} & \textbf{40.78} & \textbf{57.87} & \textbf{111.84} & \textbf{0.2724} & \textbf{9.36} & \textbf{30.64} & \textbf{48.09} & \textbf{88.09} & \textbf{0.2097} & 8.62 & \textbf{29.22} & \textbf{46.29} & \textbf{84.14} & 0.1984 & \textbf{32.06} & \textbf{68.23} & \textbf{80.85} & \textbf{181.13} & \textbf{0.4797}\\
\addlinespace[1pt]
\bottomrule
\end{tabular}}
\end{table*}

\begin{figure}[t]
    \centering

    \begin{minipage}[t]{0.48\linewidth}
        \centering
        \includegraphics[width=\linewidth]
        {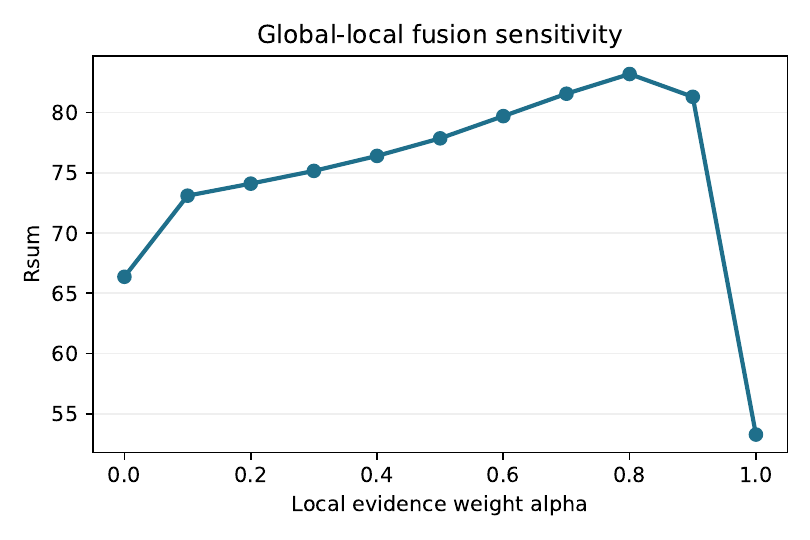}

        \small (a) Global--local weight $\alpha$.
    \end{minipage}
    \hfill
    \begin{minipage}[t]{0.48\linewidth}
        \centering
        \includegraphics[width=\linewidth]
        {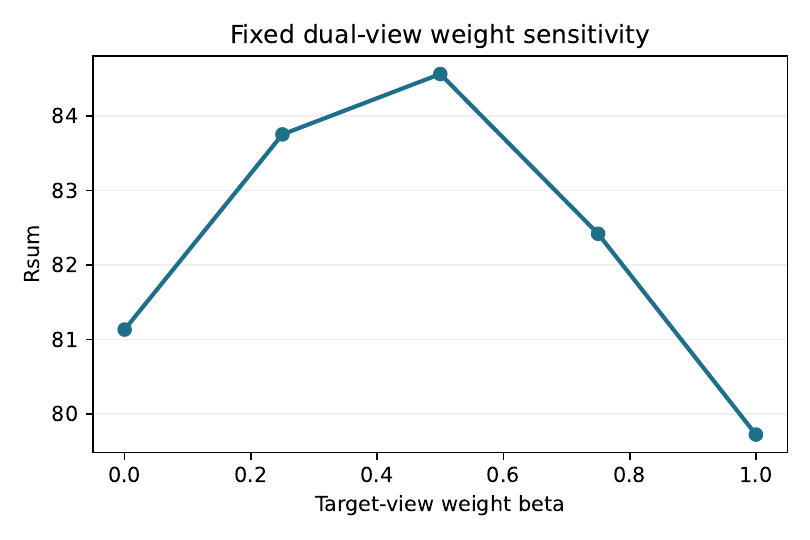}

        \small (b) Context--Target weight $\beta$.
    \end{minipage}

    \caption{
    Mean test Rsum over 56 equally weighted settings. The $\alpha$ sweep
    fixes $\beta=0.5$. The $\beta$ sweep selects $\alpha$ on validation
    for each setting and each $\beta$.
    }
    \label{fig:fusion-sensitivity}
\end{figure}

\begin{figure*}[!t]
    \centering
    \includegraphics[width=0.9\textwidth]{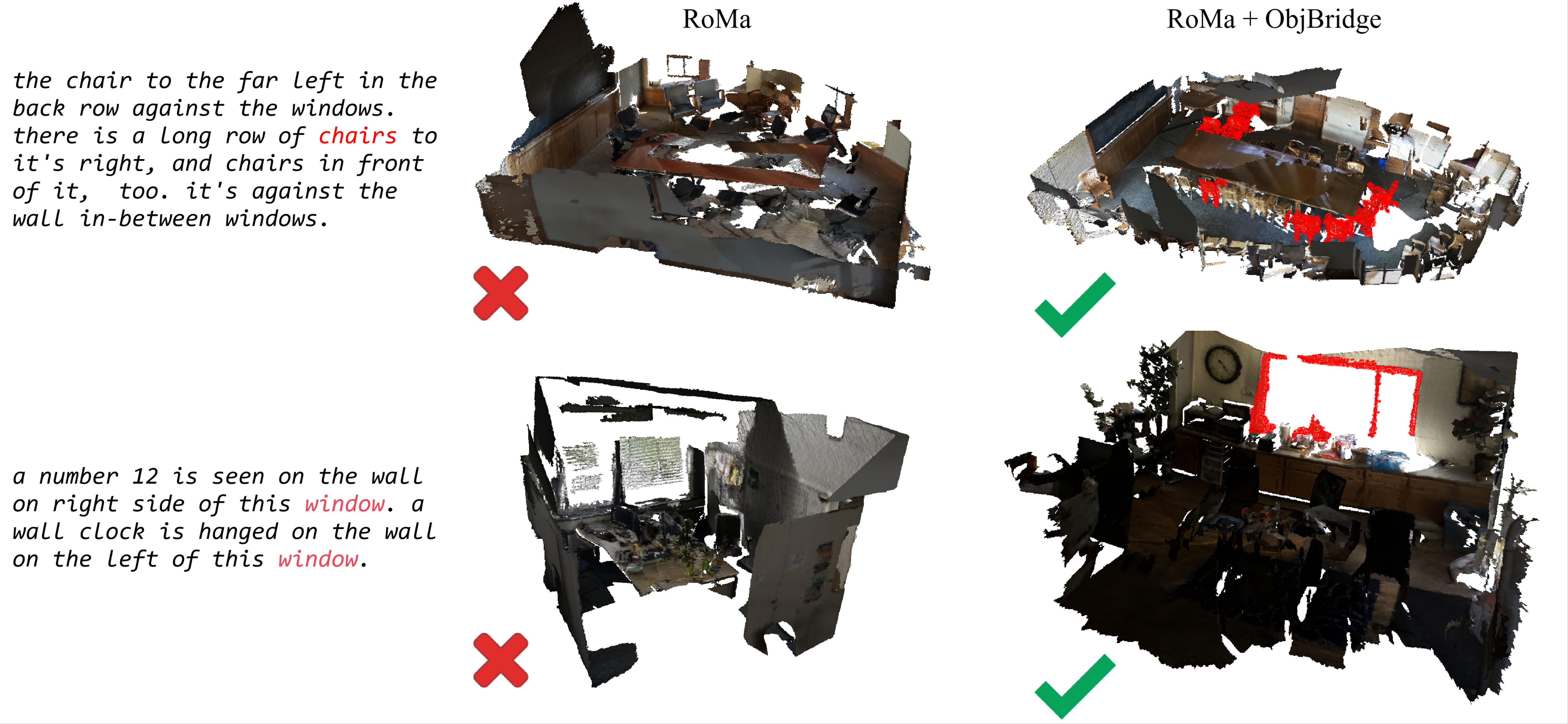}
    \caption{
    Qualitative comparison of RoMa with and without \method{}.
    Object-level evidence promotes scenes better aligned with fine-grained
    query cues, highlighted in red.
    }
    \label{fig:qualitative}
\end{figure*}

\paragraph{Overall retrieval performance.}
Rsum and R@10 improve in all 56 settings in Table~\ref{tab:main-rq1}.
R@1, R@5, and MRR improve in 50, 55, and 54 settings, respectively.
Macro Rsum rises from 66.37 to 84.56 and macro MRR from .1643 to .2081.
Rsum gains range from $+1.21$ to $+47.59$, with a median of $+18.26$.
\method{} augments each frozen retriever without parameter
updates. The reported comparisons use fusion weights selected separately
on validation for each setting.

\subsection{Ablation Study}
\label{sec:ablation}

\paragraph{Component ablation.}
Table~\ref{tab:component-ablation} examines the contributions of the
global scene retrieval score and the two object-level language views.
When used independently, the Context and Target views achieve Rsum scores
of 47.02 and 44.80, respectively, while combining them increases Rsum to
53.28.
This consistent improvement across all metrics indicates that the two
language views provide complementary object-level evidence.
Nevertheless, dual-view object evidence alone remains 13.09 Rsum points
below the global scene retrieval baseline, suggesting that fine-grained object
correspondence cannot replace holistic scene-level compatibility.
Adding either Context or Target evidence to the global scene retrieval score raises
Rsum from 66.37 to 81.13 and 79.72, respectively, while combining both
further improves it to 84.56.
These results demonstrate complementarity at two levels: Context and
Target provide complementary local cues, while their object-level
evidence further complements the global scene representation.

\begin{table}[t]
    \centering
    \caption{
    Component ablation of \method{}, averaged equally over all
    56 configurations of global scene retrieval method, text encoder, and dataset.
    Global denotes the frozen global scene retrieval score, while Context and
    Target denote the two object-level evidence views.
    Fusion variants select $\alpha$ on the validation set.
    }
    \label{tab:component-ablation}
    \scriptsize
    \setlength{\tabcolsep}{3.0pt}
    \renewcommand{\arraystretch}{1.08}
    \begin{tabular}{ccc|ccccc}
        \toprule
        Global & Context & Target
        & R@1 & R@5 & R@10 & Rsum & MRR \\
        \midrule
        $\checkmark$ & & &
        7.01 & 23.43 & 35.93 & 66.37 & .1643 \\

        & $\checkmark$ & &
        4.26 & 16.21 & 26.54 & 47.02 & .1194 \\

        & & $\checkmark$ &
        3.95 & 15.83 & 25.02 & 44.80 & .1128 \\

        & $\checkmark$ & $\checkmark$ &
        5.37 & 18.98 & 28.93 & 53.28 & .1356 \\

        $\checkmark$ & $\checkmark$ & &
        9.13 & 28.89 & 43.12 & 81.13 & .1992 \\

        $\checkmark$ & & $\checkmark$ &
        9.06 & 28.44 & 42.22 & 79.72 & .1964 \\

        $\checkmark$ & $\checkmark$ & $\checkmark$ &
        \textbf{9.83} & \textbf{30.20} & \textbf{44.53}
        & \textbf{84.56} & \textbf{.2081} \\
        \bottomrule
    \end{tabular}
\end{table}

\paragraph{Object-to-scene evidence lifting.}
Max yields 84.56 Rsum and .2081 MRR, exceeding Top-$3$ Mean by
3.52 Rsum points (Table~\ref{tab:lifting}). A look-alike object can give
an incorrect scene a high Max score, especially when the target proposal
is missing or fragmented. Confidence and size filters screen proposals,
and the global score can offset a spurious local match when it favors
the correct scene.

\begin{table}[t]
    \centering
    \caption{Object-to-scene lifting over 56 settings. Each operator
    selects its global/local coefficient on validation.}
    \label{tab:lifting}
    \scriptsize
    \setlength{\tabcolsep}{3.2pt}
    \begin{tabular}{lccccc}
        \toprule
        Lifting & R@1 & R@5 & R@10 & Rsum & MRR\\
        \midrule
        Mean & 8.98 & 28.00 & 41.93 & 78.91 & .1950\\
        Top-5 Mean & 9.01 & 27.91 & 41.17 & 78.08 & .1941\\
        Top-3 Mean & 9.37 & 29.00 & 42.67 & 81.04 & .2009\\
        LogSumExp & 8.63 & 26.80 & 40.28 & 75.72 & .1882\\
        \textbf{Max} & \textbf{9.83} & \textbf{30.20}
        & \textbf{44.53} & \textbf{84.56} & \textbf{.2081}\\
        \bottomrule
    \end{tabular}
\end{table}

\paragraph{Generality across frozen components.}

\textit{Effect of the 3D foundation model.}
Table~\ref{tab:3d-fm-ablation} replaces the language--3D model while
keeping the remaining pipeline fixed.
ULIP-2, Uni3D, and OpenShape improve Rsum over the frozen global baseline
by $+1.77$, $+4.69$, and $+18.19$, respectively.
The consistent gains show that \method{} is not tied to a specific
language--3D model, while the substantial variation indicates that
stronger object representations yield better scene-level evidence.

\begin{table}[t]
    \centering
    \caption{
    Effect of different 3D foundation models, averaged equally over all
    56 configurations of global scene retrieval method, text encoder, and dataset.
    OneFormer3D proposals and all subsequent evidence lifting and fusion
    procedures are kept fixed.
    For each foundation model, $\alpha$ is selected on the validation set
    and fixed for test evaluation.
    }
    \label{tab:3d-fm-ablation}
    \scriptsize
    \setlength{\tabcolsep}{3.6pt}
    \renewcommand{\arraystretch}{1.08}
    \begin{tabular}{lccccc|c}
        \toprule
        3D FM & R@1 & R@5 & R@10 & Rsum & MRR & $\Delta$Rsum \\
        \midrule
        Global Scene Retrieval
        & 7.01 & 23.43 & 35.93 & 66.37 & .1643 & -- \\

        ULIP-2
        & 7.33 & 24.11 & 36.70 & 68.14 & .1690 & +1.77 \\

        Uni3D
        & 7.74 & 25.25 & 38.08 & 71.06 & .1756 & +4.69 \\

        OpenShape
        & \textbf{9.83} & \textbf{30.20} & \textbf{44.53}
        & \textbf{84.56} & \textbf{.2081} & \textbf{+18.19} \\
        \bottomrule
    \end{tabular}
\end{table}

\textit{Effect of object proposal source.}
OneFormer3D, Mask3D, and ground-truth ScanNet proposals yield macro Rsum of 84.56, 85.18, and 91.43, respectively (Table~\ref{tab:proposal-source}), demonstrating that ObjBridge is compatible with different object proposal sources.

\begin{table}[t]
    \centering
    \caption{
    Effect of object proposal sources, macro-averaged over 56 settings. Full results are provided in Appendix~\ref{app:proposal-source}.
    }
    \label{tab:proposal-source}
    \scriptsize
    \setlength{\tabcolsep}{5.0pt}
    \renewcommand{\arraystretch}{1.05}
    \begin{tabular}{lcc}
        \toprule
        Proposal source & Rsum & MRR \\
        \midrule
        Global Retrieval
        & 66.37 & .1643 \\

        OneFormer3D
        & 84.56 & .2081 \\

        Mask3D
        & 85.18 & .2112 \\

        GT ScanNet (reference)
        & \textbf{91.43} & \textbf{.2254} \\
        \bottomrule
    \end{tabular}
\end{table}

\paragraph{Proposal sensitivity.}
With fixed fusion weights, all four ScanRefer/Sr3D settings outperform
Global at each tested threshold from .10 to .85. At .99, ScanRefer with
RoMa--BERT falls to 84.96 Rsum (Global: 102.20), with 45 of 141 scenes
lacking proposals. At the default threshold .8, a cap of 20 loses at
most .61 Rsum relative to 200. A cap of one drops ScanRefer with
RoMa--BERT from 111.84 to 92.91. Tables~\ref{tab:proposal-sweep-scanrefer-roma}--\ref{tab:proposal-sweep-sr3d-vse} report the full sweeps.

\textit{Effect of the target parser.}
On ScanRefer, Qwen2.5~\cite{yang2024qwen25}, Gemma~2~\cite{gemma2}, and
Mistral~7B~\cite{mistral7b} improve Rsum in all 14 settings. Their mean
Rsum values are 81.90, 80.36, and 82.05, respectively, versus 61.08 for
Global. Appendix~\ref{app:parser-generation} describes generation settings, and Table~\ref{tab:parser-full} reports the full results.

\paragraph{Sensitivity to fusion weights.}
For sensitivity analysis, we generalize the dual-view
fusion to $S_{\mathrm{obj}}=(1-\beta)S_{\mathrm{ctx}}
+\beta S_{\mathrm{tgt}}$.
A single shared $\alpha=0.5$ improves Rsum in all
56 settings, raising the macro average from 66.37
to 77.86. The retrospective fixed-weight sweep
achieves 83.20 at $\alpha=0.8$, compared with 84.56
when selecting $\alpha$ independently on validation
for each setting. Figure~\ref{fig:fusion-sensitivity}
also favors equal Context and Target weights
($\beta=0.5$).

\paragraph{Efficiency.}
End-to-end retrieval, from raw text to the final
full-gallery ranking returned to the CPU,
averaged 2.278 s/query (P95: 4.182 s) on RTX 3090
GPUs with batch size one and preloaded models
and galleries. We timed 14,000 query runs across
56 settings, eight with GPU sharing. Separate profiling measured 1.48 s
for target generation and 0.368 ms for object scoring and fusion.
OneFormer3D proposal extraction, OpenShape encoding, and bank construction
took 4.11 min for 352 scenes with prepared inputs. Object features and
metadata occupied 7.32--8.87 MiB per test gallery.

\paragraph{Relational queries.}
Figure~\ref{fig:qualitative} illustrates retrieval gains from local cues.
On automatically identified relational queries, both views improve
RoMa--BERT over Global. Context leads on ScanRefer (113.98 vs.\ 109.75
Rsum), and Target leads on Sr3D (84.89 vs.\ 83.14). On separate subsets,
deleting relation--reference phrases from Context with Global, Target,
and $\alpha$ fixed gives paired 95\% intervals spanning zero for the Rsum
differences. Appendix~\ref{app:relational-proposal-diagnostics} reports the full analysis.

\section{Limitations}

ObjBridge inherits the limitations of its object
proposal generator and pretrained language--3D
representations. Although the context-preserving
view retains relational cues, the framework lacks
explicit inter-object reasoning. Configuration-specific
fusion requires labeled validation queries, although
a shared weight improves Rsum across all 56 settings.
Moreover, full-gallery object matching scales linearly
with the number of cached object representations,
leaving its scalability to substantially larger galleries
unexplored.

\section{Conclusion}

We introduced \method{}, a training-free bridge that adapts object-level
language--3D correspondence to full-gallery text-to-3D scene retrieval.
Rather than replacing an existing global retriever, \method{} complements
its holistic scene relevance with localized evidence obtained from
reusable per-scene object banks.
Context-preserving and target-focused language views independently query
the same object-centric representation space, and their strongest matches
are lifted to scene-level evidence and fused with the frozen global score.

\method{} improves Rsum in all 56 settings reported in
Table~\ref{tab:main-rq1}.
Ablations further demonstrate the complementarity of the two language
views and of global and object-level evidence, while experiments with
different language--3D models and proposal sources confirm the generality
of the bridge.
These results show that object-centric pretrained representations can be
reused as lightweight retrieval evidence for improving scene-level 3D
retrieval without retraining the underlying models.

\bigskip

\appendix
\setcounter{table}{0}
\renewcommand{\thetable}{S\arabic{table}}
\section*{Appendix}
This appendix provides additional experimental
and reproducibility details for \method{}.
Section~\ref{app:splits} describes benchmark construction,
scene-disjoint dataset splits, and the full-gallery
evaluation protocol.
Section~\ref{app:implementation} documents implementation
details, frozen components, global-retriever training,
hyperparameter selection, target-parser prompts, generation
settings, and complete parser-comparison results.
Section~\ref{app:additional-results} presents additional
analyses of configuration-level retrieval gains, fusion
weights, score normalization, object proposal sources,
language--3D foundation models, language-view granularity,
object-to-scene lifting, computational efficiency, and
paired bootstrap statistics.
Section~\ref{app:relational-proposal-diagnostics} provides
detailed relational-query analyses and proposal-sensitivity
experiments.

Unless otherwise specified, all supplementary experiments
follow the default \method{} protocol: frozen OneFormer3D
proposals, OpenShape object representations,
Qwen2.5-7B-Instruct target extraction, complementary
Context and Target language views, Max lifting,
fixed $\beta=0.5$, raw-score fusion, and full-gallery
retrieval without candidate truncation.
The global--object fusion coefficient $\alpha$ is selected
on the validation split for each configuration and is
frozen before test evaluation.

\section{Dataset Construction and Split Statistics}
\label{app:splits}

\paragraph{Benchmark sources and construction.}
For ScanRefer~\cite{chen2020scanrefer},
Nr3D~\cite{achlioptas2020referit3d}, and
SceneDepict-3D2T~\cite{roma}, we reuse the processed
text--scene benchmark data released with the official
RoMa implementation~\cite{roma}.
Each benchmark uses its corresponding textual
descriptions and query--scene associations.

For Sr3D, which is not provided in the same retrieval
form, we construct a corresponding text-to-scene
benchmark by associating Sr3D descriptions with
gallery scenes through their \texttt{scan\_id} mapping.
The gallery-side scene data are reused from the RoMa
benchmark, while the textual queries are taken from
the original Sr3D annotations.

During Sr3D benchmark construction, for each eligible
gallery scene, we retain ten associated descriptions
sampled without replacement. The original
\texttt{source\_csv\_row} of every retained description
is preserved in the resulting manifest, allowing each
query to be traced back to its source annotation.
This produces a fixed Sr3D query--scene benchmark
with exactly ten textual descriptions per eligible scene.

\paragraph{Scene-level repartitioning.}
After constructing the four query--scene benchmarks, we apply the same
scene-disjoint repartitioning protocol to all datasets. The original
validation scenes are retained as the final test split, while the original
training scenes are partitioned into new training and validation sets using
deterministic seed 20260720. Scene IDs are used as the grouping unit, so all
descriptions associated with the same scene are assigned to the same split.
Consequently, no scene or any of its associated queries is shared across
training, validation, and test sets.

For retrieval evaluation, the scene associated with each textual description
is treated as its unique ground-truth retrieval target. Multiple descriptions
of the same scene remain independent queries, whereas each scene appears only
once in the gallery. The complete set of unique scenes in each validation or
test split forms the corresponding retrieval gallery.

\paragraph{Upstream segmentation splits.}
For both OneFormer3D and Mask3D, all retrieval validation
scenes belong to the official upstream ScanNet segmentation
training split, whereas all retrieval test scenes belong
to the separate upstream segmentation validation split.
Both proposal generators use pretrained checkpoints
trained only on the upstream segmentation training split.
Consequently, the retrieval test scenes are not included
in the training data of either proposal generator.

\paragraph{Query preservation after benchmark construction.}
Once the benchmark manifests are constructed, the
repartitioning stage performs no further query
subsampling, text normalization, or object-category
filtering. For ScanRefer, Nr3D, and SceneDepict-3D2T,
the corresponding RoMa-provided query--scene entries
are retained. For Sr3D, the ten descriptions selected
for each eligible scene during benchmark construction
are fixed before repartitioning and are subsequently
preserved unchanged.

We verify that the textual queries and their associated
scene identifiers correspond to their respective
source benchmarks across all retrieval splits.

We further verify after repartitioning that every scene
in the training, validation, and test splits of all four
benchmarks is associated with exactly ten queries.
The resulting scene and query counts are reported in
Table~\ref{tab:split-statistics}.

\begin{table}[t]
    \centering
    \caption{Scene-disjoint benchmark statistics. Parentheses denote the
    number of textual queries.}
    \label{tab:split-statistics}
    \footnotesize
    \begin{tabular}{lrrr}
        \toprule
        Dataset & Train & Validation & Test\\
        \midrule
        ScanRefer        & 478 (4780) & 84 (840) & 141 (1410)\\
        Nr3D             & 478 (4780) & 84 (840) & 141 (1410)\\
        Sr3D             & 403 (4030) & 64 (640) & 116 (1160)\\
        SceneDepict-3D2T & 479 (4790) & 85 (850) & 141 (1410)\\
        \bottomrule
    \end{tabular}
\end{table}

\paragraph{Retraining and evaluation protocol.}
All global scene retrieval methods compared in the paper are retrained from
their official implementations using the above repartitioned benchmarks.
Thus, all baseline and ObjBridge comparisons are conducted under the same
training, validation, and test partitions; no baseline result or retrieval
checkpoint obtained under the original RoMa split is reused.

Every validation and test query is scored against every scene in its
corresponding gallery, with no candidate truncation. For each
retriever--text-encoder--dataset configuration, the fusion coefficient
$\alpha$ is selected from $\{0,.01,\ldots,1\}$ according to validation Rsum
and is then fixed for test evaluation. Test-set statistics are not used for
either global-retriever checkpoint selection or $\alpha$ selection.

\paragraph{Evaluation metrics.}
Each query has a single ground-truth scene and is ranked against every
scene in the corresponding split gallery. Let $r_i$ denote the rank of
the ground-truth scene for query $i$, and let $N$ denote the number of
queries. We compute
\begin{align}
R@K &= \frac{100}{N}\sum_{i=1}^{N}\mathbb{I}[r_i \le K],\\
Rsum &= R@1 + R@5 + R@10,\\
MRR &= \frac{1}{N}\sum_{i=1}^{N}\frac{1}{r_i}.
\end{align}
Higher values indicate better retrieval performance. For per-dataset
summaries, each metric is averaged equally over the 14
retriever--encoder configurations associated with that dataset. Overall
macro results are averaged equally over all 56
retriever--encoder--dataset configurations. These aggregates are not
weighted by the number of queries in each dataset.

\paragraph{Background references.}
Readers unfamiliar with text-to-3D scene retrieval may refer to
ScanRefer~\cite{chen2020scanrefer},
ReferIt3D~\cite{achlioptas2020referit3d}, and
RoMa~\cite{roma} for the underlying task formulations, datasets, and
retrieval protocols. Background on pretrained language--3D
representations is provided by OpenShape~\cite{openshape},
ULIP-2~\cite{ulip2}, and Uni3D~\cite{uni3d}. Readers interested in the
gallery-side instance construction may further consult
OneFormer3D~\cite{kolodiazhnyi2024oneformer3d} and Mask3D~\cite{schult2023mask3d}.
Together with the implementation and checkpoint details reported below,
these references provide the background needed to reproduce the
experimental pipeline.

\section{Detailed Implementation and Reproducibility Settings}
\label{app:implementation}

\subsection{Default ObjBridge Configuration}
\label{app:default-config}

Unless otherwise specified, all experiments use
OneFormer3D~\cite{kolodiazhnyi2024oneformer3d}
as the frozen object proposal generator
and OpenShape~\cite{openshape} as the frozen
language--3D representation model.
The target-focused language view is constructed by
Qwen2.5-7B-Instruct~\cite{yang2024qwen25},
while the context-preserving view directly uses
the original query.
Query--object similarities are lifted to the scene level
using Max, and the two language views are combined
with the fixed balanced weight $\beta=0.5$.

The resulting object evidence is fused directly with the frozen global
retrieval score in the raw score spaces, without score normalization or a
learned calibration module. Retrieval is performed over the complete gallery;
no candidate truncation is applied at either validation or test time. All
proposal generators, language--3D models, language models, and trained global
retrievers remain frozen during ObjBridge inference.

\subsection{Gallery-Side Object Processing}
\label{app:object-processing}

For each gallery scene, OneFormer3D produces a set of instance proposals.
The proposals are first sorted in descending order of instance confidence
and truncated to at most 200 proposals per scene. During export, proposals
with confidence below $0.8$ or containing fewer than 200 points are skipped.
As a result, the final number of exported proposals for a scene can be smaller
than 200.

Each retained proposal is represented as an XYZRGB point set containing
10,000 points. Points are uniformly sampled using a deterministic
per-instance random generator. Sampling is performed without replacement
when a proposal contains at least 10,000 points and with replacement
otherwise. The per-instance random seed is derived from the global seed and
the first eight hexadecimal digits of the SHA-256 hash of the instance path,
with the resulting value reduced modulo $2^{32}$. This makes point sampling
deterministic and reproducible for each exported instance.

Normalization is applied after point sampling. The sampled XYZ coordinates
are first centered by subtracting their centroid and are then divided by the
maximum Euclidean norm of the centered points, yielding a unit-sphere
normalization. RGB values are read from the exported PLY files as
\texttt{uint8} values and converted to floating-point values in $[0,1]$ by
division by 255. If RGB information is unavailable for an instance, a constant
RGB value of $0.4$ is used for all points. No additional coordinate-axis
rotation, z-up transformation, or extra geometric scaling is applied. The
final input to the language--3D encoder is therefore a six-channel
XYZRGB tensor in \texttt{float32} format.

For the default configuration, we use the OpenShape
PointBERT--ViT-bigG-14 RGB model. Each proposal is encoded into a
1280-dimensional representation and $\ell_2$-normalized before similarity
computation. Proposal extraction and object encoding are performed once
offline for each gallery scene. The resulting object features are cached
together with their scene IDs and reused for all queries in the corresponding
benchmark split.

These cached proposal features constitute the gallery-side object bank used
by the full-gallery scoring procedure described next.

\subsection{Language--3D Foundation Model Settings}
\label{app:fm-settings}

ObjBridge requires only a pretrained language--3D model that maps textual
queries and object-level point clouds into a shared embedding space.
We evaluate OpenShape~\cite{openshape},
Uni3D~\cite{uni3d}, and ULIP-2~\cite{ulip2} under the same
ObjBridge interface. For each model, we use the paired 3D and text encoders from its
corresponding pretrained checkpoint and compute query--object similarities
in the resulting joint embedding space.

To ensure a controlled comparison, all three models operate on the same
set of filtered OneFormer3D instance proposals. The proposal identities,
target parser, Context--Target construction, object-to-scene lifting
operator, global retriever, and full-gallery fusion protocol remain
unchanged. The retained instances are encoded independently by each
language--3D model, and the resulting model-specific object features are
cached before retrieval evaluation. Table~\ref{tab:fm-implementation}
summarizes the corresponding model instantiations.

\begin{table*}[tp]
\centering
\caption{Language--3D foundation-model instantiations in ObjBridge.
All models are frozen and use the same filtered OneFormer3D instance
proposals, target parser, dual-view construction, Max lifting, and
full-gallery raw-score fusion.}
\label{tab:fm-implementation}
\footnotesize
\setlength{\tabcolsep}{3pt}
\renewcommand{\arraystretch}{1.08}
\begin{tabular}{llp{.18\textwidth}p{.34\textwidth}c}
\toprule
Model &
3D encoder &
Text encoder &
Object input and feature caching &
Dim. \\
\midrule

ULIP-2 &
PointBERT &
Paired ULIP-2 text encoder &
The shared OneFormer3D instances are represented by deterministic
10,000-point XYZRGB inputs, with unit-sphere XYZ normalization and RGB
values in $[0,1]$, and are encoded once and cached with ULIP-2. &
1280 \\

Uni3D &
Uni3D-G &
Paired EVA02 text encoder in the Uni3D embedding space &
The same OneFormer3D instance proposals are encoded once with Uni3D, and
the resulting Uni3D object features are cached for evaluation. Point-count
metadata are not retained in this feature cache. &
1024 \\

OpenShape &
PointBERT &
ViT-bigG-14 text encoder &
The shared OneFormer3D instances are represented by deterministic
10,000-point XYZRGB inputs, with unit-sphere XYZ normalization and RGB
values in $[0,1]$, and are encoded once and cached with OpenShape. &
1280 \\

\bottomrule
\end{tabular}
\end{table*}

All proposal filtering is completed before model-specific feature
encoding. Therefore, the absence of point-count metadata in the Uni3D
feature cache does not change the retained proposal set. All object and
text features are $\ell_2$-normalized before cosine similarity
computation. No language--3D model is fine-tuned or otherwise updated.
For every foundation-model substitution, the resulting object-level
similarities are processed by the same frozen ObjBridge procedure.
The fusion coefficient $\alpha$ is selected independently on the
validation split for each foundation model and is then frozen for the
corresponding test evaluation.

\subsection{Full-Gallery Scoring and Fusion}
\label{app:full-gallery-implementation}

At inference time, the original query and its target-focused view are encoded
using the text encoder paired with the selected language--3D model. Both text
representations and cached object representations are $\ell_2$-normalized,
so query--object compatibility is computed by dot product, equivalent to
cosine similarity.

For each scene and each language view, the maximum similarity over all
retained object proposals is used as scene-level object evidence. If
$S_{\mathrm{ctx}}$ and $S_{\mathrm{tgt}}$ denote the Context and Target
scores, respectively, the default object score is

\[
S_{\mathrm{obj}}
=
(1-\beta)S_{\mathrm{ctx}}
+
\beta S_{\mathrm{tgt}},
\qquad \beta=0.5.
\]

The final retrieval score is computed as

\[
S_{\mathrm{final}}
=
(1-\alpha)S_{\mathrm{global}}
+
\alpha S_{\mathrm{obj}}.
\]

All scores are fused directly in their original score spaces. No
min--max normalization, z-score normalization, softmax calibration, or
learned score transformation is applied. Object evidence is evaluated for
every scene in the gallery rather than only for candidates selected by the
global retriever.

For a scene with no retained proposal after filtering, the corresponding
view-specific object score is set to $-1$, following Eq.~(10) of the main
paper.

\subsection{Hyperparameter Selection and Test Protocol}
\label{app:hyperparameters}

\paragraph{Fixed design choices and validation-selected parameters.}
The global--object fusion coefficient $\alpha$ is the only
configuration-specific hyperparameter selected in the main evaluation.
For each retriever--encoder--dataset configuration, $\alpha$ is selected
on the validation split from
\[
\alpha \in \{0,0.01,0.02,\ldots,1.00\}
\]
by maximizing validation Rsum, with ties broken sequentially by higher
MRR, higher R@1, and smaller $\alpha$. The selected coefficient is then
frozen for the corresponding test evaluation.

All remaining components of the main ObjBridge protocol are shared fixed
design choices rather than configuration-specific tuned hyperparameters.
These include the balanced Context--Target coefficient $\beta=0.5$, Max
object-to-scene lifting, raw-score fusion, proposal filtering, and cached
gallery-side object features. These settings are applied identically
across all 56 main configurations. The sensitivity experiments reported
later evaluate alternative choices retrospectively and are not used to
select or revise the reported main-test configuration.

\subsection{Global Retriever Training}
\label{app:retriever-training}

We retrain seven global scene retrievers:
VSE++~\cite{vsepp},
VSE$\infty$~\cite{vseinfty},
CHAN~\cite{chan},
ESA~\cite{esa},
RCL-SGRAF~\cite{rcl},
CRCL~\cite{crcl}, and
RoMa~\cite{roma}.
All retrievers use adapted implementations based on their official
codebases and are trained on the scene-disjoint benchmarks described in
Appendix~\ref{app:splits}. No result or checkpoint
trained under the original RoMa split is reused.

Because the compared retrievers have substantially different optimization
dynamics, we do not impose a common number of training epochs. Instead,
each retriever--encoder--dataset configuration is trained to convergence
using the optimization procedure of its adapted implementation. Training is
continued until validation retrieval performance has stabilized under the
corresponding learning-rate schedule. Checkpoints are evaluated throughout
training, and the checkpoint achieving the highest validation
text-to-scene R@1 is retained as the final global retriever.

After checkpoint selection, all parameters of the global retriever are
frozen. Its full-gallery query--scene similarity matrices are computed once,
cached, and reused across all ObjBridge experiments under the same
retriever--encoder--dataset configuration.

Global-retriever checkpoint selection and ObjBridge hyperparameter
selection are conducted independently. The global checkpoint is selected
using validation R@1. After this checkpoint has been fixed, the
global--object fusion coefficient $\alpha$ is selected using validation
Rsum, as described in Appendix~\ref{app:hyperparameters}. No test-set
statistic is used for training termination, checkpoint selection, or
fusion-coefficient selection. Retraining is required only to establish the
global retrievers under the new scene-disjoint splits; ObjBridge itself
introduces no additional training.

\paragraph{Shared architecture settings.}
Table~\ref{tab:common-retriever-settings} summarizes recurring architecture
and optimization settings shared by the adapted implementations.
Encoder-specific entries apply only to the configurations indicated in the
final column.

\begin{table}[t]
\centering
\caption{Shared architecture and optimization settings of the global
scene retrievers.}
\label{tab:common-retriever-settings}
\footnotesize
\setlength{\tabcolsep}{4pt}
\renewcommand{\arraystretch}{1.05}
\begin{tabular}{lcc}
\toprule
Parameter & Value & Applicability \\
\midrule
3D input feature dimension & 1024 & All \\
Joint embedding dimension & 1024 & All \\
Word embedding dimension & 300 & Bi-GRU \\
GRU layers & 1 & Bi-GRU \\
Number of scene patches & 200 & All \\
Gradient clipping & 2.0 & All \\
\bottomrule
\end{tabular}
\end{table}

\paragraph{Retriever-specific optimization.}
Each retriever retains the optimizer, matching objective, learning-rate
configuration, and architectural components of its adapted implementation
rather than being forced into a single common training recipe. The principal
differences are summarized in Table~\ref{tab:baseline-settings}. Training
duration is not treated as a model-selection hyperparameter; all
configurations are trained until convergence and are selected using the same
validation text-to-scene R@1 criterion.

\begin{table*}[tp]
\centering
\caption{Principal retriever-specific optimization and matching settings.
Weight decay for BERT configurations follows the parameter grouping of the
corresponding implementation.}
\label{tab:baseline-settings}
\footnotesize
\setlength{\tabcolsep}{4pt}
\renewcommand{\arraystretch}{1.05}
\begin{tabular}{lccccc}
\toprule
Retriever &
Bi-GRU optimizer &
BERT optimizer &
BERT LR &
Weight decay &
Margin \\
\midrule
VSE++ &
Adam &
AdamW &
$3\times10^{-5}$ &
$0.01$ for BERT groups &
$0.2$ \\

VSE$\infty$ &
AdamW &
AdamW &
$3\times10^{-5}$ &
$10^{-4}$ &
$0.2$ \\

CHAN &
AdamW &
AdamW &
$0.1\times$ base LR &
$10^{-4}$ &
$0.05$ \\

ESA &
AdamW &
AdamW &
$0.1\times$ base LR &
$0$ &
$0.2$ \\

RCL-SGRAF &
Adam &
AdamW &
$3\times10^{-5}$ &
$10^{-4}$ &
$0.2$ \\

CRCL &
AdamW &
AdamW &
$3\times10^{-5}$ &
$0.01$ for BERT groups &
$0.2$ \\

RoMa &
AdamW &
AdamW &
Released configuration &
Released configuration &
$0.2$ \\
\bottomrule
\end{tabular}
\end{table*}

\paragraph{Method-specific implementation details.}
RCL-SGRAF uses
\texttt{module\_name=SGR},
\texttt{noise\_ratio=0}, and
\texttt{sim\_dim=256}.
CHAN uses margin $0.05$ together with VHACoding and LSEPooling.
CRCL follows its original four-stage optimization procedure.
For BERT-based configurations, weight decay follows the parameter grouping
defined by the corresponding implementation; the values in
Table~\ref{tab:baseline-settings} therefore denote the applicable decayed
parameter groups rather than a uniform decay applied to the entire model.

Other configuration-dependent optimization details, including batch sizes,
learning-rate schedules, and convergence budgets, follow the adapted
implementation of each retriever and are recorded in the released
configuration files and experiment manifest. Importantly, all methods use
the same scene-disjoint training, validation, and test partitions and the
same validation text-to-scene R@1 checkpoint-selection criterion.
ObjBridge is applied only after the corresponding global retriever has been
selected and frozen.

\paragraph{Frozen artifacts and checkpoint mapping.}
For each retriever--encoder--dataset configuration, we retain one
validation-selected global retrieval checkpoint. The selected checkpoint is
frozen before ObjBridge evaluation and is not updated during object-evidence
construction or fusion.

The default ObjBridge configuration uses OneFormer3D proposals, the
OpenShape PointBERT--ViT-bigG-14 RGB checkpoint
(\path{openshape-pointbert-vitg14-rgb/model.pt}), and
Qwen2.5-7B-Instruct for target-focused query construction. The complete
mapping between experimental configurations, training configurations, and
frozen global checkpoints is recorded in the released experiment manifest.

\subsection{Randomness, Runs, and Computing Environment}
\label{app:reproducibility}

\paragraph{Randomness and number of runs.}
The scene-level dataset repartitioning uses deterministic seed 20260720.
All random seeds used for baseline training and preprocessing are fixed before
test evaluation. ObjBridge itself introduces no additional training; once the
global scores, object features, and target-focused descriptions are fixed,
full-gallery object matching, Max lifting, and score fusion are deterministic.

Each retriever--encoder--dataset configuration is trained once using a
fixed random seed. The checkpoint with the highest validation
text-to-scene R@1 during that run is retained as the final global retriever.
All reported global-retrieval results therefore correspond to one
validation-selected checkpoint per configuration rather than an average
over multiple training seeds.

\paragraph{Computing environment.}
All experiments, including global retriever training, object proposal
generation, language--3D feature extraction, component-substitution
experiments, and ObjBridge evaluation, were conducted in a common
computing environment on a server equipped with two NVIDIA RTX 3090 GPUs.
The hardware and software configuration is summarized in
Table~\ref{tab:computing-environment}.

\begin{table}[t]
\centering
\caption{Computing environment used for all experiments.}
\label{tab:computing-environment}
\footnotesize
\setlength{\tabcolsep}{5pt}
\renewcommand{\arraystretch}{1.05}
\begin{tabular}{lp{0.62\columnwidth}}
\toprule
Component & Specification \\
\midrule
GPU & 2$\times$ NVIDIA RTX 3090 \\
GPU memory & 24 GB per GPU \\
CPU & 2$\times$ Intel Xeon Gold 6148 @ 2.40 GHz
(80 logical CPUs) \\
System memory & 256 GiB \\
Operating system & Ubuntu 22.04.5 LTS \\
Python & 3.9.18 \\
PyTorch & 2.7.0+cu118 \\
CUDA runtime & 11.8 \\
Transformers & 4.57.6 \\
\bottomrule
\end{tabular}
\end{table}

\subsection{Prompt Template}
\label{app:parser-prompt}

For all parser variants, we use the same instruction and output format.
The system prompt is:

\begin{quote}
\begin{lstlisting}[
    numbers=none,
    basicstyle=\small\ttfamily,
    xleftmargin=0pt,
    breaklines=true,
    columns=fullflexible
]
Extract one focal physical object phrase from an indoor scene
description. Return exactly one complete JSON object and nothing else.
\end{lstlisting}
\end{quote}

The user prompt is:

\begin{quote}
\begin{lstlisting}[
    numbers=none,
    basicstyle=\small\ttfamily,
    xleftmargin=0pt,
    breaklines=true,
    columns=fullflexible
]
Description: <description>

Choose the single most retrieval-discriminative concrete object
mentioned in the description. Copy its shortest complete noun phrase
exactly as a contiguous span from the description, preserving useful
color, material, size, or shape attributes. Do not paraphrase and do not
return a room or abstract relation.

Return only:

{"global": null, "objects":
 [{"id": "t0", "phrase": "exact phrase", "attrs": []}],
 "relations": []}
\end{lstlisting}
\end{quote}

Here, \texttt{<description>} is replaced by the original retrieval query.
Although the parser output follows a JSON format for robust automatic
processing, only the extracted \texttt{phrase} field is used to construct
the target-focused view.

\paragraph{Retry and parser-side recovery.}
For malformed JSON, invalid formatting, or an extracted phrase that fails
the span constraint, the parser repeats generation for at most
$1+\texttt{parse\_retries}$ attempts. In the focal-object pipeline used
for the final experiments, we set
\texttt{parse\_retries=1}: the original prompt is attempted first, followed
by one compact fallback prompt if the initial output is invalid.

The parser implementation distinguishes structured and focal-object modes.
In structured mode, if all generation attempts fail, the parser first tries
to recover a valid phrase from the raw model output and, if recovery remains
unsuccessful, falls back to the annotation-provided
\texttt{object\_name}. In focal-object mode, no prefix-based phrase
recovery is applied. A record that remains invalid after retry is stored
with \texttt{status="error"}, together with the error message and raw
model output. Model-loading or CUDA failures terminate the run rather than
falling back to CPU inference. Interrupted parsing jobs can be resumed with
\texttt{--retry-errors}, which regenerates only previously failed records.

\paragraph{Downstream fallback for failed parses.}
A parser-produced target phrase is used only when the corresponding record
has \texttt{status="ok"} and contains a valid
\texttt{objects[].phrase}. Otherwise, the original complete description is
used as the target-focused query:
\[
q_{\mathrm{tgt}} = q,
\]
and the record is marked with \texttt{parse\_fallback=True}. Therefore,
queries with parsing failures are neither removed from evaluation nor
allowed to terminate target construction. The strict target-building mode
requires that every query have a corresponding parse record, but an existing
error record still follows the complete-description fallback above.

Because ObjBridge does not use a parser-reliability gate, this fallback does
not reduce the method to the frozen global retriever. Instead, the complete
description is used for both language views, giving
\[
S_{\mathrm{tgt}} = S_{\mathrm{ctx}},
\qquad
S_{\mathrm{obj}} = S_{\mathrm{ctx}},
\]
and hence
\[
S_{\mathrm{final}}
=
(1-\alpha)S_{\mathrm{global}}
+
\alpha S_{\mathrm{ctx}}.
\]

Thus, parser failure falls back to context-preserving
object evidence rather than global-only retrieval.
Setting $\alpha=0$ exactly recovers the original
global retrieval scores and ranking.

\begin{table}[t]
\centering
\caption{Focal-object parsing outcomes for the final
SceneDepict-3D2T targets.}
\label{tab:parser-fallback}
\footnotesize
\setlength{\tabcolsep}{4pt}
\renewcommand{\arraystretch}{1.04}
\begin{tabular}{lrrrr}
\toprule
Split & Queries & Successful & Fallbacks & Fallback rate \\
\midrule
Validation & 850  & 841  & 9  & 1.06\% \\
Test       & 1410 & 1394 & 16 & 1.13\% \\
\bottomrule
\end{tabular}
\end{table}

As reported in Table~\ref{tab:parser-fallback}, the focal-object parser
succeeds for 98.94\% of validation queries and 98.87\% of test queries on
SceneDepict-3D2T. The target-validation procedure requires a parser success
rate of at least 95\%, exact agreement among query, parse-record, and target
keys, and every successfully extracted target phrase to occur as a contiguous
span of the original description. The final target files satisfy all three
conditions.

This design intentionally removes relational and scene-level context from
the target view.
Such information remains available through the complementary context view,
which directly uses the complete original query.

\subsection{Generation Configuration}
\label{app:parser-generation}

We apply the same decoding protocol to
Qwen2.5-7B-Instruct~\cite{yang2024qwen25},
Gemma~2~9B~IT~\cite{gemma2},
and Mistral~7B~Instruct~v0.3~\cite{mistral7b}.
Models are loaded using the Hugging Face causal
language-model interface and their corresponding
tokenizer chat templates.

Generation uses greedy decoding with
\texttt{do\_sample=False} and a maximum of 256 newly generated tokens.
Therefore, sampling parameters such as temperature, top-$p$, and top-$k$
are not used.
The random seed is fixed to 0 for Python, PyTorch, and all available CUDA
devices.
All language models are used in inference mode without parameter updates.

For models whose native chat template supports a system role, the system
and user prompts above are provided as separate messages.
If a tokenizer does not support a system message, we concatenate the same
system instruction and user prompt into a single user turn before applying
the model's native chat template.
Thus, the semantic instructions remain unchanged across model families.

No quantization is applied in our parser implementation.
Model precision is determined by the loaded checkpoint and the configured
inference dtype.
The main experiments use the same decoding configuration for all parser
variants.

The generated sequence is first searched for the first complete JSON
object.
After JSON parsing, we require the output to contain exactly one object.
Let the resulting phrase be $q_{\mathrm{tgt}}$ and the original query be
$q$.
We retain $q_{\mathrm{tgt}}$ only if it is an exact contiguous textual span
of $q$; otherwise parsing is considered unsuccessful.
This constraint prevents the language model from
introducing object names or attributes that are absent
from the input query.
Parsing failures are retried and handled by the
complete-description fallback described in
Appendix~\ref{app:parser-prompt}.

\subsection{Complete Parser Comparison}
\label{app:parser-results}

We further report configuration-level results for the parser robustness
experiment summarized in the main paper.
The experiment is conducted on ScanRefer over all 14 combinations of
seven frozen global scene retrievers and two text encoders.
When replacing the default Qwen2.5 parser with Gemma~2 or Mistral~7B,
we keep the global retriever, gallery-side object proposals, object
features, language--3D model, object-evidence computation, and the
Qwen-selected validation fusion coefficients fixed.
Consequently, the only changed component is the language model used to
construct the target-focused query.

\begin{table}[t]
\centering
\caption{
Effect of the target parser on ScanRefer.
Rsum is reported for each global retriever--text
encoder configuration.
The Global column denotes the common frozen
global retrieval baseline.
Fusion coefficients selected with the default
Qwen2.5 parser on the validation set are kept fixed
when evaluating Gemma~2 and Mistral~7B.
}
\label{tab:parser-full}
\footnotesize
\setlength{\tabcolsep}{2pt}
\begin{tabular}{llrrrr}
\toprule
Retriever & Encoder
& Global
& Qwen2.5
& Gemma~2
& Mistral~7B \\
\midrule
VSE$++$ & Bi-GRU & 37.80 & 66.31 & 63.26 & 66.81 \\
VSE$++$ & BERT   & 30.85 & 64.89 & 63.40 & 64.89 \\

VSE$\infty$ & Bi-GRU & 48.87 & 73.97 & 71.63 & 75.04 \\
VSE$\infty$ & BERT   & 81.56 & 95.25 & 94.54 & 96.10 \\

CHAN & Bi-GRU & 42.48 & 68.94 & 68.01 & 69.50 \\
CHAN & BERT   & 66.74 & 84.11 & 83.12 & 84.47 \\

RCL-SGRAF & Bi-GRU & 56.38 & 79.93 & 78.37 & 79.79 \\
RCL-SGRAF & BERT   & 62.91 & 87.30 & 84.68 & 86.60 \\

ESA & Bi-GRU & 62.91 & 81.70 & 78.94 & 81.35 \\
ESA & BERT   & 50.14 & 68.51 & 68.16 & 69.79 \\

CRCL & Bi-GRU & 74.33 & 90.28 & 89.43 & 90.21 \\
CRCL & BERT   & 55.67 & 80.07 & 78.37 & 79.22 \\

RoMa & Bi-GRU & 82.34 & 93.55 & 92.13 & 92.98 \\
RoMa & BERT   & 102.20 & 111.84 & 111.06 & 111.91 \\
\midrule
Macro average
& --
& 61.08
& 81.90
& 80.36
& 82.05 \\
\bottomrule
\end{tabular}
\end{table}

All three parsers improve every retriever--encoder configuration over its
corresponding frozen global baseline.
Their macro-average Rsum scores are 81.90, 80.36, and 82.05 for
Qwen2.5, Gemma~2, and Mistral~7B, respectively, corresponding to a
range of only 1.68 Rsum points.
These results indicate that the benefit of target-focused object evidence
is not specific to a particular language-model family, although the
choice of parser can moderately affect the strength of the extracted
local evidence.

\section{Additional Experiments and Analyses}
\label{app:additional-results}

\subsection{Fusion-Weight Robustness}

\paragraph{Configuration-Level Fusion and Gain Audit}

For each retriever--encoder--dataset configuration, the fusion coefficient
$\alpha$ is selected independently on the validation split from
$\{0,.01,\ldots,1\}$ by maximizing validation Rsum. Ties are broken
sequentially by higher validation MRR, higher validation R@1, and finally
smaller $\alpha$. The selected coefficient is then frozen and used
unchanged for the corresponding test evaluation, with no test-set
information involved in coefficient selection.

Tables~\ref{tab:gain-audit-gru} and~\ref{tab:gain-audit-bert} report the
validation-selected $\alpha$ and test-set gains over the corresponding
frozen global retrievers for the Bi-GRU and BERT configurations,
respectively. In both tables,
$\Delta=\mathrm{ObjBridge}-\mathrm{Global}$.

\begin{table}[t]
\centering
\caption{Validation-selected fusion coefficients and test-set gains over
the frozen global retrievers for the 28 Bi-GRU configurations.}
\label{tab:gain-audit-gru}
\footnotesize
\setlength{\tabcolsep}{2pt}
\renewcommand{\arraystretch}{1.02}

\begin{tabular}{@{}llcrrr@{}}
\toprule
& & & \multicolumn{3}{c}{Test-set gain} \\
\cmidrule(lr){4-6}
Retriever & Dataset & $\alpha$
& $\Delta$R@1 & $\Delta$Rsum & $\Delta$MRR \\
\midrule

VSE++ & ScanRefer        & .01 & +3.69 & +28.51 & +.0656 \\
      & Nr3D             & .70 & +3.90 & +29.65 & +.0695 \\
      & Sr3D             & .78 & +0.09 &  +6.12 & +.0078 \\
      & SceneDepict-3D2T & .01 & +6.53 & +38.94 & +.1017 \\

\addlinespace[2pt]
VSE$\infty$ & ScanRefer        & .92 & +4.61 & +25.10 & +.0690 \\
            & Nr3D             & .27 & +4.89 & +47.09 & +.1054 \\
            & Sr3D             & .90 & +1.98 & +20.18 & +.0441 \\
            & SceneDepict-3D2T & .74 & +2.91 &  +8.08 & +.0294 \\

\addlinespace[2pt]
CHAN & ScanRefer        & .11 & +4.05 & +26.46 & +.0645 \\
     & Nr3D             & .86 & +4.05 & +38.79 & +.0853 \\
     & Sr3D             & .75 & +0.08 &  +3.88 & +.0028 \\
     & SceneDepict-3D2T & .67 & +6.31 & +27.66 & +.0810 \\

\addlinespace[2pt]
ESA & ScanRefer        & .86 & +3.19 & +18.79 & +.0484 \\
    & Nr3D             & .82 & +3.05 & +24.11 & +.0555 \\
    & Sr3D             & .75 & +0.52 &  +8.36 & +.0152 \\
    & SceneDepict-3D2T & .81 & +3.62 &  +9.29 & +.0371 \\

\addlinespace[2pt]
RCL-SGRAF & ScanRefer        & .80 & +4.68 & +23.55 & +.0577 \\
          & Nr3D             & .77 & +4.32 & +30.07 & +.0690 \\
          & Sr3D             & .78 & +0.17 &  +8.80 & +.0133 \\
          & SceneDepict-3D2T & .83 & +5.47 & +22.13 & +.0611 \\

\addlinespace[2pt]
CRCL & ScanRefer        & .91 & +4.25 & +15.95 & +.0508 \\
     & Nr3D             & .90 & +2.19 & +23.83 & +.0496 \\
     & Sr3D             & .85 & -0.60 &  +7.85 & +.0058 \\
     & SceneDepict-3D2T & .34 & +0.50 &  +3.48 & +.0049 \\

\addlinespace[2pt]
RoMa & ScanRefer        & .83 & +2.41 & +11.21 & +.0333 \\
     & Nr3D             & .81 & +1.34 & +18.66 & +.0380 \\
     & Sr3D             & .77 & +0.95 &  +6.64 & +.0123 \\
     & SceneDepict-3D2T & .66 & +1.06 &  +3.69 & +.0095 \\

\bottomrule
\end{tabular}
\end{table}

\begin{table}[t]
\centering
\caption{Validation-selected fusion coefficients and test-set gains over
the frozen global retrievers for the 28 BERT configurations.}
\label{tab:gain-audit-bert}
\footnotesize
\setlength{\tabcolsep}{2pt}
\renewcommand{\arraystretch}{1.02}

\begin{tabular}{@{}llcrrr@{}}
\toprule
& & & \multicolumn{3}{c}{Test-set gain} \\
\cmidrule(lr){4-6}
Retriever & Dataset & $\alpha$
& $\Delta$R@1 & $\Delta$Rsum & $\Delta$MRR \\
\midrule

VSE++ & ScanRefer        & .07 & +4.61 & +34.04 & +.0787 \\
      & Nr3D             & .11 & +4.33 & +43.12 & +.0939 \\
      & Sr3D             & .03 & +1.46 & +16.38 & +.0296 \\
      & SceneDepict-3D2T & .87 & +5.03 & +18.80 & +.0589 \\

\addlinespace[2pt]
VSE$\infty$ & ScanRefer        & .85 & +2.48 & +13.69 & +.0377 \\
            & Nr3D             & .85 & +2.98 & +18.16 & +.0422 \\
            & Sr3D             & .72 & -0.09 &  +4.31 & +.0064 \\
            & SceneDepict-3D2T & .84 & +2.20 &  +8.09 & +.0240 \\

\addlinespace[2pt]
CHAN & ScanRefer        & .70 & +3.33 & +17.37 & +.0474 \\
     & Nr3D             & .59 & +3.34 & +22.69 & +.0526 \\
     & Sr3D             & .68 & -1.90 &  +1.90 & -.0085 \\
     & SceneDepict-3D2T & .86 & +4.04 & +16.67 & +.0423 \\

\addlinespace[2pt]
ESA & ScanRefer        & .10 & +2.84 & +18.37 & +.0473 \\
    & Nr3D             & .29 & +4.89 & +47.59 & +.1055 \\
    & Sr3D             & .97 & +1.90 & +20.09 & +.0440 \\
    & SceneDepict-3D2T & .73 & +3.19 &  +7.73 & +.0307 \\

\addlinespace[2pt]
RCL-SGRAF & ScanRefer        & .88 & +4.61 & +24.39 & +.0580 \\
          & Nr3D             & .79 & +3.55 & +24.68 & +.0588 \\
          & Sr3D             & .65 & -0.09 &  +6.81 & +.0101 \\
          & SceneDepict-3D2T & .83 & +4.54 & +20.36 & +.0559 \\

\addlinespace[2pt]
CRCL & ScanRefer        & .86 & +3.98 & +24.40 & +.0576 \\
     & Nr3D             & .93 & +4.40 & +20.00 & +.0559 \\
     & Sr3D             & .83 & -0.34 &  +6.89 & +.0019 \\
     & SceneDepict-3D2T & .83 & +4.11 & +14.11 & +.0399 \\

\addlinespace[2pt]
RoMa & ScanRefer        & .81 & +2.20 &  +9.64 & +.0297 \\
     & Nr3D             & .79 & +3.54 & +15.61 & +.0456 \\
     & Sr3D             & .61 & -0.95 &  +1.21 & -.0026 \\
     & SceneDepict-3D2T & .61 & +3.83 &  +4.75 & +.0248 \\

\bottomrule
\end{tabular}
\end{table}

Across all 56 configurations in
Tables~\ref{tab:gain-audit-gru} and~\ref{tab:gain-audit-bert},
the selected $\alpha$ values range from $.01$ to $.97$, with a mean of
$.6766$ and a median of $.785$.

The configuration-level audit shows that ObjBridge improves Rsum in all
56 evaluated configurations, including settings in which R@1 or MRR does
not improve. Specifically, all 56 configurations achieve positive Rsum
gains, while 50 improve R@1 and 54 improve MRR. This pattern is consistent
with the model-selection criterion, since $\alpha$ is selected using
validation Rsum rather than an individual recall metric or MRR.

The selected coefficients vary substantially across configurations,
reflecting differences in the scale and calibration of the raw global
retrieval and object-evidence scores across retrievers, encoders, and
datasets. Accordingly, $\alpha$ should be interpreted as a
configuration-specific fusion coefficient rather than as the fractional
semantic contribution of object-level evidence.

\paragraph{Robustness to a Shared Fusion Weight}
\label{app:fixed-alpha}

To assess whether the gains depend on configuration-specific fusion-weight
selection, we repeat the complete main evaluation using a single shared
$\alpha=0.5$ for all 56 retriever--encoder--dataset configurations.
No validation-based weight selection is performed in this experiment;
all other settings, including full-gallery retrieval, raw-score fusion,
and the fixed dual-view coefficient $\beta=0.5$, remain unchanged.

Table~\ref{tab:fixed-alpha} reports the resulting Rsum gains over the
corresponding frozen global retrievers.
With the same $\alpha=0.5$ used throughout, ObjBridge improves Rsum in
all 56 configurations.

\begin{table}[t]
\centering
\caption{
Test-set Rsum gains with a single shared fusion coefficient
$\alpha=0.5$.
Each entry reports
$\Delta\mathrm{Rsum}=\mathrm{ObjBridge}-\mathrm{Global}$.
No configuration-specific weight selection is used.
}
\label{tab:fixed-alpha}
\footnotesize
\setlength{\tabcolsep}{1pt}
\renewcommand{\arraystretch}{1.03}

\begin{tabular}{@{}llrrrr@{}}
\toprule
Retriever & Encoder
& ScanRefer & Nr3D & Sr3D & \shortstack[r]{SceneDepict-\\3D2T} \\
\midrule

VSE++       & Bi-GRU & +23.05 & +20.35 & +5.09 & +35.25 \\
VSE$\infty$ & Bi-GRU &  +6.59 & +47.37 & +19.74 & +4.32 \\
CHAN        & Bi-GRU & +24.40 & +20.07 & +4.40 & +24.25 \\
ESA         & Bi-GRU &  +6.74 &  +8.09 & +5.43 & +3.55 \\
RCL-SGRAF   & Bi-GRU & +13.05 & +12.70 & +5.69 & +6.31 \\
CRCL        & Bi-GRU &  +5.32 &  +4.26 & +3.19 & +4.47 \\
RoMa        & Bi-GRU &  +5.25 &  +5.04 & +3.02 & +3.90 \\

\addlinespace[2pt]

VSE++       & BERT & +32.55 & +46.46 & +15.78 & +6.74 \\
VSE$\infty$ & BERT &  +3.90 &  +4.68 &  +2.41 & +5.25 \\
CHAN        & BERT & +11.42 & +19.07 &  +2.33 & +6.67 \\
ESA         & BERT & +16.46 & +47.45 & +19.74 & +5.39 \\
RCL-SGRAF   & BERT &  +7.94 &  +8.66 &  +5.34 & +6.03 \\
CRCL        & BERT &  +9.15 &  +3.12 &  +3.10 & +6.81 \\
RoMa        & BERT &  +5.96 &  +6.39 &  +0.60 & +3.27 \\

\bottomrule
\end{tabular}
\end{table}

Using a single shared $\alpha=0.5$, macro-averaged Rsum increases from
66.37 for the frozen global retrievers to 77.86 with ObjBridge, an
improvement of 11.49 points.
The configuration-level gains range from +0.60 to +47.45 points, with a
median of +6.35, and remain positive in all 56 settings.

Validation-selected coefficients further raise macro Rsum to 84.56,
showing that configuration-specific calibration can provide additional
benefit.
However, the consistent improvements obtained with a single shared
coefficient demonstrate that the effectiveness of ObjBridge does not
depend on per-configuration fusion-weight tuning.

\paragraph{Fusion and Normalization}
\label{app:sensitivity}

The main ObjBridge protocol directly combines the global and object
scores in their original score spaces. Raw-score fusion is treated as a
fixed shared design choice and is not selected separately for individual
configurations.

We retrospectively compare raw fusion with min--max normalization,
z-score normalization, and rank-based fusion. For each rule, the
coefficient $\alpha$ is independently selected using validation Rsum and
then frozen for test evaluation. These alternative results quantify the
sensitivity of ObjBridge to the score-combination rule; they are not used
to select or revise the main test protocol.

Raw-score fusion achieves the strongest aggregate performance among the
evaluated rules, while the normalized alternatives remain competitive.
This result indicates that the effectiveness of ObjBridge does not depend
on a learned calibration module or a particular score-normalization
procedure.

\begin{table}[t]
    \centering
    \caption{Macro sensitivity to a globally fixed $\alpha$.}
    \label{tab:appendix-alpha}
    \footnotesize
    \begin{tabular}{rccccc}
        \toprule
        $\alpha$ & R@1 & R@5 & R@10 & Rsum & MRR\\
        \midrule
        0.0 & 7.01 & 23.43 & 35.93 & 66.37 & .1643\\
        0.2 & 8.03 & 26.29 & 39.77 & 74.10 & .1825\\
        0.4 & 8.48 & 27.10 & 40.83 & 76.41 & .1884\\
        0.6 & 9.07 & 28.38 & 42.26 & 79.71 & .1965\\
        0.8 & \textbf{9.69} & \textbf{29.72} & \textbf{43.79}
        & \textbf{83.20} & \textbf{.2053}\\
        1.0 & 5.37 & 18.98 & 28.93 & 53.28 & .1356\\
        \bottomrule
    \end{tabular}
\end{table}

\begin{table}[t]
    \centering
    \caption{Score-fusion alternatives over 56 settings.}
    \label{tab:appendix-normalization}
    \footnotesize
    \begin{tabular}{lccccc}
        \toprule
        Rule & R@1 & R@5 & R@10 & Rsum & MRR\\
        \midrule
        \textbf{Raw} & \textbf{9.83} & \textbf{30.20}
        & \textbf{44.53} & \textbf{84.56} & \textbf{.2081}\\
        Min--max & 9.74 & 29.92 & 44.00 & 83.67 & .2062\\
        Z-score & 9.59 & 29.69 & 43.80 & 83.09 & .2044\\
        Rank & 8.64 & 27.65 & 41.52 & 77.81 & .1915\\
        \bottomrule
    \end{tabular}
\end{table}

Each rule selects $\alpha$ on validation.
Raw fusion is the fixed protocol evaluated by the main matrix.  The alternative
test results quantify score-rule sensitivity retrospectively.

\paragraph{Language-View and Fusion Sensitivity}
\label{app:sensitivity-details}

For each fixed language-view weight, $\alpha$ remains independently
selected on validation for every retriever--encoder--dataset setting.
\begin{table}[t]
\centering
\caption{Rsum sensitivity to the fixed Context--Target weight $\beta$.  Values are averaged over the 14 retriever--encoder configurations in each dataset.}
\label{tab:app-beta-dataset}
\footnotesize
\setlength{\tabcolsep}{3pt}
\begin{tabular}{@{}rrrrrr@{}}
\toprule
$\beta$ & ScanRefer & Nr3D & Sr3D & SceneDepict-3D2T & Macro\\
\midrule
0.00 & 79.39 & 64.22 & 59.92 & 121.00 & 81.13\\
0.25 & 81.48 & 67.46 & 61.22 & 124.85 & 83.75\\
0.50 & \textbf{81.90} & \textbf{68.31} & \textbf{62.00} & \textbf{126.05} & \textbf{84.56}\\
0.75 & 79.45 & 65.53 & 61.02 & 123.67 & 82.42\\
1.00 & 76.15 & 62.16 & 59.74 & 120.84 & 79.72\\
\bottomrule
\end{tabular}
\end{table}

\paragraph{Globally Fixed Fusion Weight}
This retrospective sweep fixes one $\alpha$ for every configuration; it is
therefore distinct from the main protocol, which selects $\alpha$ per setting
on validation.
\begin{table}[t]
\centering
\caption{Rsum sensitivity to a globally fixed fusion weight $\alpha$.  Values are averaged over the 14 retriever--encoder configurations in each dataset.}
\label{tab:app-alpha-dataset}
\footnotesize
\setlength{\tabcolsep}{4pt}
\begin{tabular}{@{}rrrrrr@{}}
\toprule
$\alpha$ & ScanRefer & Nr3D & Sr3D & SceneDepict-3D2T & Macro\\
\midrule
0.0 & 61.08 & 39.45 & 53.47 & 111.49 & 66.37\\
0.1 & 69.31 & 50.35 & 57.62 & 115.14 & 73.10\\
0.2 & 69.97 & 51.93 & 58.10 & 116.41 & 74.10\\
0.3 & 70.79 & 53.61 & 58.78 & 117.47 & 75.16\\
0.4 & 71.79 & 55.55 & 59.58 & 118.71 & 76.41\\
0.5 & 73.35 & 57.57 & 60.31 & 120.22 & 77.86\\
0.6 & 75.09 & 60.43 & 61.17 & 122.15 & 79.71\\
0.7 & 77.51 & 63.59 & 61.27 & 123.90 & 81.57\\
0.8 & \textbf{79.35} & \textbf{67.48} & \textbf{60.78} & \textbf{125.20} & \textbf{83.20}\\
0.9 & 79.66 & 69.54 & 56.00 & 120.04 & 81.31\\
1.0 & 58.58 & 58.58 & 33.97 & 61.99 & 53.28\\
\bottomrule
\end{tabular}
\end{table}

\subsection{Robustness to Object Proposal Sources}
\label{app:proposal-source}

We examine whether ObjBridge depends on a particular object-proposal
source by replacing the default
OneFormer3D~\cite{kolodiazhnyi2024oneformer3d} proposals with
Mask3D~\cite{schult2023mask3d} predictions and ground-truth
ScanNet~\cite{dai2017scannet} instances while keeping the remaining
pipeline unchanged.
All proposal sources are encoded by the same frozen OpenShape model and
use the same Context--Target query formulation with $\beta=0.5$, Max
lifting, raw-score fusion, and full-gallery evaluation.
For each proposal source, the fusion coefficient $\alpha$ is selected
independently on the validation split for every
retriever--encoder--dataset configuration and is then frozen for the
corresponding test evaluation.

\paragraph{Proposal-source construction.}
Mask3D uses the official ScanNet200 configuration
and the pretrained checkpoint
\path{scannet200/scannet200_val.ckpt}.
This checkpoint is trained on the official ScanNet
training split, with the upstream validation split
held out from training.
Predicted instances are sorted by confidence,
filtered to retain proposals with confidence at
least $.6$ and at least 200 points, and truncated
to at most 200 instances per scene.
Predicted semantic classes are retained only as
provenance and are never used in retrieval scoring.

Ground-truth instances are reconstructed from the ScanNet aggregation
groups and segment maps, filtered to contain at least 200 points, sorted
by instance size, and truncated to at most 200 instances per scene.
Ground-truth semantic labels are likewise used only for provenance and
are not provided to OpenShape or to the fusion rule.

We use ground-truth instances as a proposal-source
reference rather than as a deployable component.
They do not constitute a strict upper bound on
the complete retrieval pipeline, since different
proposal sets may interact differently with the
frozen language--3D representation, evidence lifting,
and score fusion.

\begin{table}[t]
\centering
\caption{Proposal-source results averaged equally over all 56 configurations.}
\label{tab:app-proposal-macro}
\footnotesize
\setlength{\tabcolsep}{4pt}
\begin{tabular}{@{}lrrrrr@{}}
\toprule
Source & R@1 & R@5 & R@10 & Rsum & MRR\\
\midrule
OneFormer3D & 9.83 & 30.20 & 44.53 & 84.56 & .2081\\
Mask3D & 10.09 & 30.48 & 44.61 & 85.18 & .2112\\
GT ScanNet (reference) & 11.03 & 32.83 & 47.57 & 91.43 & .2254\\
\bottomrule
\end{tabular}
\end{table}

Table~\ref{tab:app-proposal-macro} shows that the gains of ObjBridge are
not specific to the default OneFormer3D proposals.
Replacing OneFormer3D with Mask3D increases macro Rsum from 84.56 to
85.18, while the ground-truth reference further increases it to 91.43.
The same ordering is also observed for R@1, R@5, R@10, and MRR at the
macro level.

\begin{table*}[tp]
\centering
\caption{Proposal-source results averaged equally over the 14 retriever--encoder configurations in each dataset.}
\label{tab:app-proposal-dataset}
\footnotesize
\begin{tabular}{@{}llrrrrr@{}}
\toprule
Dataset & Proposal source & R@1 & R@5 & R@10 & Rsum & MRR\\
\midrule
ScanRefer & OneFormer3D & 9.20 & 29.18 & 43.53 & 81.90 & .2015\\
 & Mask3D & 10.04 & 30.99 & 46.11 & 87.14 & .2146\\
 & GT ScanNet (reference) & 10.44 & 31.82 & 46.80 & 89.06 & .2187\\
\addlinespace[1pt]
Nr3D & OneFormer3D & 6.75 & 24.29 & 37.26 & 68.31 & .1661\\
 & Mask3D & 4.92 & 18.63 & 30.55 & 54.10 & .1342\\
 & GT ScanNet (reference) & 7.92 & 26.68 & 40.67 & 75.27 & .1833\\
\addlinespace[1pt]
Sr3D & OneFormer3D & 5.33 & 21.16 & 35.50 & 62.00 & .1471\\
 & Mask3D & 6.15 & 23.67 & 37.28 & 67.11 & .1621\\
 & GT ScanNet (reference) & 6.41 & 23.77 & 37.75 & 67.93 & .1637\\
\addlinespace[1pt]
SceneDepict-3D2T & OneFormer3D & 18.04 & 46.19 & 61.82 & 126.05 & .3178\\
 & Mask3D & 19.25 & 48.64 & 64.49 & 132.38 & .3338\\
 & GT ScanNet (reference) & 19.37 & 49.03 & 65.06 & 133.45 & .3361\\
\addlinespace[1pt]
\bottomrule
\end{tabular}
\end{table*}

The dataset-level results in
Table~\ref{tab:app-proposal-dataset}
provide a more detailed comparison of the three
proposal sources.
The macro results demonstrate that ObjBridge
is compatible with different object proposal
generators without modifying or retraining
the downstream retrieval framework.

At the same time, ground-truth instances do not constitute a strict
configuration-level upper bound.
The final retrieval score is determined not only by proposal accuracy,
but also by how the resulting instances are represented by the frozen
language--3D model and how their evidence interacts with the global
retrieval score.
Accordingly, the experiment should be interpreted as a proposal-source
robustness analysis and an indication of remaining headroom from stronger
instance proposals, rather than as an evaluation of proposal quality
itself.

\paragraph{Configuration-level proposal-source results.}
We further report the complete proposal-source comparison for all 56
retriever--encoder--dataset configurations in
Tables~\ref{tab:proposal-source-scanrefer}--%
\ref{tab:proposal-source-nr3d}.
For every proposal source, the fusion coefficient $\alpha$ is selected
independently on validation Rsum and then frozen for test evaluation.
All three sources use the same frozen OpenShape model, dual language
views with $\beta=0.5$, Max lifting, raw-score fusion, and full-gallery
retrieval. Each table entry reports
$\alpha$; R@1/R@5/R@10/Rsum/MRR.

\begin{table*}[t]
\centering
\caption{Configuration-level comparison of object proposal sources on ScanRefer. Each source uses OpenShape object features, dual language views ($\beta=0.5$), max lifting, raw-score fusion, and full-gallery retrieval. The format in each proposal-source column is $\alpha$; R@1/R@5/R@10/Rsum/MRR, where $\alpha$ is selected on validation Rsum.}
\label{tab:proposal-source-scanrefer}
\scriptsize
\setlength{\tabcolsep}{2.5pt}
\renewcommand{\arraystretch}{1.05}
\resizebox{\textwidth}{!}{%
\begin{tabular}{llccc}
\toprule
Retriever & Encoder & OneFormer3D & Mask3D & GT ScanNet \\
\midrule
VSE$++$ & Bi-GRU & $0.01$; 6.74/23.83/35.74/66.31/0.1636 & $0.02$; 7.87/24.61/39.22/71.7/0.18 & $0.02$; 8.23/25.46/39.72/73.4/0.1828 \\
VSE$++$ & BERT & $0.07$; 6.67/23.19/35.04/64.89/0.1598 & $0.1$; 7.38/24.89/39.65/71.91/0.1747 & $0.07$; 8.01/26.24/39.93/74.18/0.1789 \\
VSE$\infty$ & Bi-GRU & $0.92$; 8.87/26.03/39.08/73.97/0.1878 & $0.95$; 9.5/27.38/40.71/77.59/0.1995 & $0.94$; 10.07/28.09/41.56/79.72/0.2014 \\
VSE$\infty$ & BERT & $0.85$; 11.49/34.75/49.01/95.25/0.2368 & $0.85$; 13.05/36.74/50.71/100.5/0.2537 & $0.89$; 12.41/36.95/51.91/101.28/0.251 \\
CHAN & Bi-GRU & $0.11$; 7.38/24.18/37.38/68.94/0.1703 & $0.25$; 7.94/26.24/41.06/75.25/0.1841 & $0.14$; 8.23/26.38/41.13/75.74/0.1864 \\
CHAN & BERT & $0.7$; 9.5/30.07/44.54/84.11/0.2095 & $0.75$; 9.65/32.41/47.09/89.15/0.2166 & $0.77$; 10/32.55/48.16/90.71/0.2216 \\
ESA & Bi-GRU & $0.86$; 9.01/29.93/42.77/81.7/0.1988 & $0.86$; 10.43/31.28/45.46/87.16/0.218 & $0.87$; 11.28/31.06/45.89/88.23/0.222 \\
ESA & BERT & $0.1$; 5.96/24.11/38.44/68.51/0.1621 & $0.57$; 7.59/25.25/41.13/73.97/0.1791 & $0.81$; 8.65/26.81/41.42/76.88/0.1881 \\
RCL-SGRAF & Bi-GRU & $0.8$; 9.72/27.38/42.84/79.93/0.1991 & $0.75$; 9.72/28.87/44.54/83.12/0.2059 & $0.84$; 9.93/31.7/47.23/88.87/0.2162 \\
RCL-SGRAF & BERT & $0.88$; 9.36/30/47.94/87.3/0.2078 & $0.89$; 9.29/31.63/49.57/90.5/0.2142 & $0.91$; 10.57/33.12/50.43/94.11/0.2233 \\
CRCL & Bi-GRU & $0.91$; 10.99/32.55/46.74/90.28/0.2254 & $0.93$; 11.49/35.11/49.72/96.31/0.2368 & $0.92$; 11.99/35.67/49.93/97.59/0.2407 \\
CRCL & BERT & $0.86$; 8.94/28.23/42.91/80.07/0.1975 & $0.84$; 9.22/29.72/45.6/84.54/0.2065 & $0.84$; 8.87/29.72/45.67/84.26/0.2045 \\
RoMa & Bi-GRU & $0.83$; 10.99/33.48/49.08/93.55/0.2306 & $0.87$; 12.27/35.74/50.85/98.87/0.2448 & $0.87$; 12.48/37.38/51.63/101.49/0.2504 \\
RoMa & BERT & $0.81$; 13.19/40.78/57.87/111.84/0.2724 & $0.84$; 15.11/43.97/60.28/119.36/0.2901 & $0.83$; 15.39/44.4/60.64/120.43/0.2946 \\
\bottomrule
\end{tabular}%
}
\end{table*}

\begin{table*}[t]
\centering
\caption{Configuration-level comparison of object proposal sources on SceneDepict-3D2T. Each source uses OpenShape object features, dual language views ($\beta=0.5$), max lifting, raw-score fusion, and full-gallery retrieval. The format in each proposal-source column is $\alpha$; R@1/R@5/R@10/Rsum/MRR, where $\alpha$ is selected on validation Rsum.}
\label{tab:proposal-source-scenedepict}
\scriptsize
\setlength{\tabcolsep}{2.5pt}
\renewcommand{\arraystretch}{1.05}
\resizebox{\textwidth}{!}{%
\begin{tabular}{llccc}
\toprule
Retriever & Encoder & OneFormer3D & Mask3D & GT ScanNet \\
\midrule
VSE$++$ & Bi-GRU & $0.01$; 8.3/23.76/36.38/68.44/0.1772 & $0.15$; 9.5/27.38/40.21/77.09/0.1972 & $0.26$; 10.28/27.87/40.64/78.79/0.201 \\
VSE$++$ & BERT & $0.87$; 14.75/43.12/58.16/116.03/0.2834 & $0.9$; 14.96/44.04/61.28/120.28/0.2922 & $0.9$; 14.89/45.04/62.34/122.27/0.2937 \\
VSE$\infty$ & Bi-GRU & $0.74$; 19.43/49.65/65.67/134.75/0.339 & $0.84$; 21.28/52.77/68.16/142.2/0.3593 & $0.85$; 22.06/51.84/70/143.9/0.3643 \\
VSE$\infty$ & BERT & $0.84$; 21.77/54.68/71.13/147.59/0.3714 & $0.87$; 24.26/57.38/73.19/154.82/0.3936 & $0.86$; 24.68/58.23/74.18/157.09/0.401 \\
CHAN & Bi-GRU & $0.67$; 11.7/34.33/49.15/95.18/0.2373 & $0.79$; 13.19/36.81/53.69/103.69/0.2562 & $0.79$; 12.7/39.15/54.04/105.89/0.2588 \\
CHAN & BERT & $0.86$; 14.82/40.71/56.67/112.2/0.2784 & $0.83$; 15.39/42.48/57.59/115.46/0.2869 & $0.82$; 15.46/42.48/57.09/115.04/0.2875 \\
ESA & Bi-GRU & $0.81$; 19.79/49.86/65.11/134.75/0.3406 & $0.8$; 21.56/52.84/68.65/143.05/0.3629 & $0.79$; 20.07/52.13/69.36/141.56/0.3524 \\
ESA & BERT & $0.73$; 22.84/54.82/72.06/149.72/0.383 & $0.79$; 24.4/59.43/74.26/158.09/0.4023 & $0.81$; 25.04/58.94/73.62/157.59/0.4064 \\
RCL-SGRAF & Bi-GRU & $0.83$; 12.77/38.79/55.96/107.52/0.2599 & $0.88$; 14.26/42.55/60.07/116.88/0.2831 & $0.86$; 14.61/43.9/60.35/118.87/0.2888 \\
RCL-SGRAF & BERT & $0.83$; 13.33/40.5/58.23/112.06/0.2712 & $0.83$; 15.6/42.27/60.64/118.51/0.2896 & $0.83$; 13.9/42.27/61.13/117.3/0.2822 \\
CRCL & Bi-GRU & $0.34$; 18.09/46.81/63.97/128.87/0.3174 & $0.47$; 18.01/47.09/65.46/130.57/0.3206 & $0.44$; 18.09/47.02/65.39/130.5/0.3206 \\
CRCL & BERT & $0.83$; 16.1/42.27/58.87/117.23/0.2935 & $0.85$; 16.74/45.96/62.27/124.96/0.3124 & $0.85$; 17.52/45.96/63.4/126.88/0.3173 \\
RoMa & Bi-GRU & $0.66$; 26.88/59.08/73.26/159.22/0.417 & $0.81$; 28.65/60.85/75.89/165.39/0.4357 & $0.83$; 28.51/61.63/76.24/166.38/0.4361 \\
RoMa & BERT & $0.61$; 32.06/68.23/80.85/181.13/0.4797 & $0.63$; 31.63/69.15/81.56/182.34/0.4814 & $0.82$; 33.4/69.93/82.98/186.31/0.4955 \\
\bottomrule
\end{tabular}%
}
\end{table*}

\begin{table*}[t]
\centering
\caption{Configuration-level comparison of object proposal sources on SR3D. Each source uses OpenShape object features, dual language views ($\beta=0.5$), max lifting, raw-score fusion, and full-gallery retrieval. The format in each proposal-source column is $\alpha$; R@1/R@5/R@10/Rsum/MRR, where $\alpha$ is selected on validation Rsum.}
\label{tab:proposal-source-sr3d}
\scriptsize
\setlength{\tabcolsep}{2.5pt}
\renewcommand{\arraystretch}{1.05}
\resizebox{\textwidth}{!}{%
\begin{tabular}{llccc}
\toprule
Retriever & Encoder & OneFormer3D & Mask3D & GT ScanNet \\
\midrule
VSE$++$ & Bi-GRU & $0.78$; 5.95/24.31/40.43/70.69/0.1659 & $0.91$; 6.21/25.43/40.43/72.07/0.1721 & $0.8$; 7.24/27.07/41.47/75.78/0.1819 \\
VSE$++$ & BERT & $0.03$; 2.84/13.71/22.67/39.22/0.0983 & $0.02$; 3.71/16.81/25.86/46.38/0.1172 & $0.04$; 3.62/16.47/26.81/46.9/0.1184 \\
VSE$\infty$ & Bi-GRU & $0.9$; 2.84/10.95/20.17/33.97/0.0907 & $0.52$; 3.62/14.57/25/43.19/0.1109 & $0.36$; 3.28/13.79/24.05/41.12/0.1059 \\
VSE$\infty$ & BERT & $0.72$; 7.67/24.14/40.09/71.9/0.1753 & $0.91$; 6.64/26.38/42.33/75.34/0.1751 & $0.9$; 7.59/26.38/44.66/78.62/0.1846 \\
CHAN & Bi-GRU & $0.75$; 5.6/20.78/35.34/61.72/0.1502 & $0.78$; 6.9/24.05/37.84/68.79/0.1722 & $0.85$; 6.03/24.91/38.28/69.22/0.1641 \\
CHAN & BERT & $0.68$; 3.19/19.91/34.4/57.5/0.1291 & $0.86$; 4.83/23.45/36.72/65/0.1461 & $0.83$; 4.74/22.84/37.07/64.66/0.1478 \\
ESA & Bi-GRU & $0.75$; 4.74/18.36/33.53/56.64/0.1356 & $0.88$; 4.91/21.21/33.88/60/0.1445 & $0.89$; 5.69/20.52/36.12/62.33/0.1513 \\
ESA & BERT & $0.97$; 2.76/10.95/20.26/33.97/0.0901 & $0.13$; 3.88/14.74/25.17/43.79/0.1121 & $0.14$; 3.36/13.97/23.88/41.21/0.1065 \\
RCL-SGRAF & Bi-GRU & $0.78$; 6.03/24.4/38.97/69.4/0.1595 & $0.72$; 7.5/26.9/40.09/74.48/0.1805 & $0.76$; 8.36/27.67/41.29/77.33/0.1847 \\
RCL-SGRAF & BERT & $0.65$; 4.74/22.5/38.02/65.26/0.1496 & $0.81$; 5.78/25/38.88/69.66/0.1637 & $0.87$; 6.38/24.22/38.79/69.4/0.1658 \\
CRCL & Bi-GRU & $0.85$; 5.95/25.69/41.12/72.76/0.1688 & $0.92$; 6.64/28.28/41.81/76.72/0.1827 & $0.93$; 8.1/27.24/41.29/76.64/0.1908 \\
CRCL & BERT & $0.83$; 5.26/23.97/41.38/70.6/0.1588 & $0.93$; 6.12/24.31/41.98/72.41/0.1692 & $0.92$; 6.29/27.16/41.55/75/0.1758 \\
RoMa & Bi-GRU & $0.77$; 8.45/27.41/44.31/80.17/0.1893 & $0.83$; 8.97/29.83/45.17/83.97/0.2033 & $0.84$; 9.57/30.26/45.78/85.6/0.2045 \\
RoMa & BERT & $0.61$; 8.62/29.22/46.29/84.14/0.1984 & $0.88$; 10.43/30.43/46.81/87.67/0.2196 & $0.72$; 9.48/30.26/47.5/87.24/0.2093 \\
\bottomrule
\end{tabular}%
}
\end{table*}

\begin{table*}[t]
\centering
\caption{Configuration-level comparison of object proposal sources on Nr3D. Each source uses OpenShape object features, dual language views ($\beta=0.5$), max lifting, raw-score fusion, and full-gallery retrieval. The format in each proposal-source column is $\alpha$; R@1/R@5/R@10/Rsum/MRR, where $\alpha$ is selected on validation Rsum.}
\label{tab:proposal-source-nr3d}
\scriptsize
\setlength{\tabcolsep}{2.5pt}
\renewcommand{\arraystretch}{1.05}
\resizebox{\textwidth}{!}{%
\begin{tabular}{llccc}
\toprule
Retriever & Encoder & OneFormer3D & Mask3D & GT ScanNet \\
\midrule
VSE$++$ & Bi-GRU & $0.7$; 6.81/23.55/34.68/65.04/0.1632 & $0.83$; 4.54/16.52/28.79/49.86/0.1254 & $0.71$; 7.16/25.74/36.88/69.79/0.1704 \\
VSE$++$ & BERT & $0.11$; 5.04/18.79/31.13/54.96/0.1332 & $0.46$; 2.7/13.05/22.34/38.09/0.0964 & $0.47$; 7.09/23.19/35.11/65.39/0.1629 \\
VSE$\infty$ & Bi-GRU & $0.27$; 5.6/21.21/31.63/58.44/0.1446 & $0.87$; 2.55/13.12/22.62/38.3/0.0962 & $0.93$; 7.3/23.48/35.25/66.03/0.1649 \\
VSE$\infty$ & BERT & $0.85$; 7.87/27.8/41.77/77.45/0.1842 & $0.88$; 5.96/23.33/36.81/66.1/0.1598 & $0.88$; 9.29/29.5/45.04/83.83/0.202 \\
CHAN & Bi-GRU & $0.86$; 5.04/20.85/31.77/57.66/0.1404 & $0.92$; 3.05/13.69/23.83/40.57/0.1036 & $0.85$; 6.17/22.34/35.46/63.97/0.1556 \\
CHAN & BERT & $0.59$; 6.67/24.33/38.37/69.36/0.1664 & $0.8$; 4.89/18.87/30.92/54.68/0.1352 & $0.74$; 7.87/29.22/44.26/81.35/0.1906 \\
ESA & Bi-GRU & $0.82$; 6.81/23.76/36.67/67.23/0.1655 & $0.91$; 5.82/17.94/28.79/52.55/0.136 & $0.9$; 7.66/27.09/41.7/76.45/0.1854 \\
ESA & BERT & $0.29$; 5.6/21.28/31.77/58.65/0.1449 & $0.06$; 2.7/12.77/22.48/37.94/0.0972 & $0.02$; 7.02/22.2/34.75/63.97/0.1622 \\
RCL-SGRAF & Bi-GRU & $0.77$; 7.16/24.11/36.74/68.01/0.1685 & $0.8$; 5.04/20.78/31.13/56.95/0.1425 & $0.81$; 6.88/26.31/40/73.19/0.1759 \\
RCL-SGRAF & BERT & $0.79$; 6.74/25.39/39.72/71.84/0.1732 & $0.85$; 5.74/20.14/33.62/59.5/0.1451 & $0.87$; 8.94/28.37/44.26/81.56/0.2012 \\
CRCL & Bi-GRU & $0.9$; 6.52/24.75/38.94/70.21/0.1692 & $0.93$; 5.32/20.85/33.9/60.07/0.1468 & $0.94$; 7.87/28.3/41.56/77.73/0.1874 \\
CRCL & BERT & $0.93$; 8.16/26.17/39.08/73.4/0.1831 & $0.91$; 5.6/20.78/34.33/60.71/0.149 & $0.92$; 8.87/26.95/42.41/78.23/0.1954 \\
RoMa & Bi-GRU & $0.81$; 7.16/27.45/41.35/75.96/0.1797 & $0.88$; 6.95/21.56/34.96/63.48/0.1589 & $0.81$; 8.72/27.94/42.41/79.08/0.1914 \\
RoMa & BERT & $0.79$; 9.36/30.64/48.09/88.09/0.2097 & $0.88$; 8.09/27.45/43.12/78.65/0.1864 & $0.83$; 10/32.91/50.28/93.19/0.2207 \\
\bottomrule
\end{tabular}%
}
\end{table*}

On ScanRefer, SceneDepict-3D2T, and Sr3D, Mask3D improves Rsum over OneFormer3D in all 42 configurations on ScanRefer, Sr3D, and SceneDepict-3D2T, but underperforms OneFormer3D on Nr3D.
These results indicate that ObjBridge is compatible
with different proposal generators, although their
relative effectiveness varies across datasets.
The ground-truth ScanNet reference improves Rsum
over OneFormer3D in all 56 configurations but
does not consistently outperform Mask3D.

\subsection{Robustness to Language--3D Foundation Models}
\label{app:foundation-models}
We further examine whether ObjBridge depends on a particular frozen
language--3D foundation model.
Keeping the default OneFormer3D proposals and the remaining ObjBridge
pipeline unchanged, we replace OpenShape with ULIP-2 and Uni3D as the
object-level language--3D representation.
For each foundation model, the same Context--Target query formulation,
$\beta=0.5$, Max lifting, raw-score fusion, and full-gallery evaluation
are used.
The fusion coefficient $\alpha$ is selected independently on the
validation split for every retriever--encoder--dataset configuration and
is then frozen for the corresponding test evaluation.

This controlled comparison evaluates the effect of replacing the frozen
language--3D representation while retaining the same proposal identities
and downstream ObjBridge protocol.

\begin{table}[!htbp]
\centering
\caption{Per-dataset language--3D foundation-model results, averaged equally over 14 retriever--encoder configurations.}
\label{tab:app-fm-dataset}
\scriptsize
\setlength{\tabcolsep}{2pt}
\begin{tabular}{@{}llrrrrr@{}}
\toprule
Dataset & Foundation model & R@1 & R@5 & R@10 & Rsum & MRR\\
\midrule
ScanRefer & ULIP-2 & 5.91 & 22.06 & 34.79 & 62.76 & .1536\\
 & Uni3D & 6.86 & 23.44 & 36.60 & 66.90 & .1650\\
 & OpenShape & 9.20 & 29.18 & 43.53 & 81.90 & .2015\\
\addlinespace[1pt]
Nr3D & ULIP-2 & 3.58 & 14.52 & 24.48 & 42.59 & .1075\\
 & Uni3D & 4.29 & 16.55 & 27.19 & 48.03 & .1199\\
 & OpenShape & 6.75 & 24.29 & 37.26 & 68.31 & .1661\\
\addlinespace[1pt]
Sr3D & ULIP-2 & 5.10 & 18.26 & 30.29 & 53.66 & .1342\\
 & Uni3D & 5.21 & 18.95 & 30.98 & 55.14 & .1361\\
 & OpenShape & 5.33 & 21.16 & 35.50 & 62.00 & .1471\\
\addlinespace[1pt]
SceneDepict-3D2T & ULIP-2 & 14.72 & 41.60 & 57.24 & 113.56 & .2805\\
 & Uni3D & 14.59 & 42.07 & 57.53 & 114.19 & .2813\\
 & OpenShape & 18.04 & 46.19 & 61.82 & 126.05 & .3178\\
\addlinespace[1pt]
\bottomrule
\end{tabular}
\end{table}

Table~\ref{tab:app-fm-dataset} shows that the same ObjBridge interface
remains effective across all three frozen language--3D foundation models.
OpenShape achieves the strongest overall results, while Uni3D generally
outperforms ULIP-2, particularly on ScanRefer and Nr3D.
The relative differences among foundation models are also reflected in
the resulting scene-retrieval performance, indicating that ObjBridge can
transfer object-level representation quality to scene-level retrieval
without modifying or retraining the bridge itself.

These results show that ObjBridge can be instantiated with all three
frozen language--3D foundation models while retaining the same
object-to-scene interface.

\subsection{Sensitivity to Language Granularity}
\label{app:language}

The main ObjBridge protocol fixes $\beta=0.5$, corresponding to an equal
average of the context-preserving and target-focused object evidence.
This value is adopted as a symmetric shared design choice and is applied
uniformly to all retriever--encoder--dataset configurations rather than
being tuned separately for individual settings.

To assess the sensitivity of this fixed choice, we retrospectively vary
the dual-view mixing coefficient over
\[
\beta \in \{0,0.25,0.50,0.75,1.00\},
\]
while keeping the proposal source, language--3D model, lifting operator,
and raw-score fusion rule unchanged. Here, $\beta=0$ uses only the
context-preserving view, $\beta=1$ uses only the target-focused view, and
intermediate values combine the two sources of object-level language
evidence. For each fixed value of $\beta$, the fusion coefficient
$\alpha$ is independently selected using validation Rsum and then frozen
for test evaluation.

\begin{table}[!htbp]
    \centering
    \caption{Retrospective sensitivity to the fixed language-view weight,
    averaged equally over all 56 configurations.}
    \label{tab:appendix-beta}
    \footnotesize
    \begin{tabular}{rccccc}
        \toprule
        $\beta$ & R@1 & R@5 & R@10 & Rsum & MRR \\
        \midrule
        0.00 & 9.13 & 28.89 & 43.12 & 81.13 & .1992 \\
        0.25 & 9.58 & 29.97 & 44.20 & 83.75 & .2058 \\
        0.50 & \textbf{9.83} & \textbf{30.20} & \textbf{44.53}
        & \textbf{84.56} & \textbf{.2081} \\
        0.75 & 9.50 & 29.38 & 43.54 & 82.42 & .2031 \\
        1.00 & 9.06 & 28.44 & 42.22 & 79.72 & .1964 \\
        \bottomrule
    \end{tabular}
\end{table}

As shown in Table~\ref{tab:appendix-beta}, the balanced setting
$\beta=0.5$ achieves the strongest aggregate performance across all five
metrics. Using either language view alone is less effective, with Rsum
decreasing to 81.13 for the context-only setting and 79.72 for the
target-only setting. The intermediate mixtures remain competitive,
indicating that the two views provide complementary retrieval evidence
rather than one view consistently dominating the other.

As a separate validation-only comparison, we also select $\beta$
independently for each retriever--encoder--dataset configuration. The
selected values are frozen before test evaluation and yield a macro test
Rsum of 83.81, which is lower than the 84.56 obtained with the single
shared value $\beta=0.5$. We therefore retain the balanced shared
coefficient in the main protocol rather than introducing additional
configuration-specific tuning.

The fixed-weight sweep is reported as a retrospective robustness analysis.
It is not used to select or revise the reported main-test configuration.

\subsection{Object-to-Scene Lifting Analysis}
\label{app:lifting}
All operators use the same frozen proposal-score matrices and independently
select $\alpha$ on validation.  Max reconstruction agrees with the canonical
cache within $1.49\times10^{-7}$.


\begin{table}[!htbp]
\centering
\caption{Per-dataset object-to-scene lifting results, averaged equally over 14 retriever--encoder configurations.}
\label{tab:app-lifting-dataset}
\scriptsize
\setlength{\tabcolsep}{2pt}
\begin{tabular}{@{}llrrrrr@{}}
\toprule
Dataset & Lifting & R@1 & R@5 & R@10 & Rsum & MRR\\
\midrule
ScanRefer & Mean & 8.21 & 26.09 & 40.57 & 74.86 & .1847\\
 & Top-5 Mean & 8.71 & 26.45 & 39.38 & 74.53 & .1875\\
 & Top-3 Mean & 8.77 & 27.55 & 41.09 & 77.42 & .1931\\
 & LogSumExp & 7.87 & 25.57 & 38.59 & 72.03 & .1791\\
 & \textbf{Max} & \textbf{9.20} & \textbf{29.18} & \textbf{43.53} & \textbf{81.90} & \textbf{.2015}\\
\addlinespace[1pt]
Nr3D & Mean & 6.19 & 21.10 & 33.84 & 61.14 & .1523\\
 & Top-5 Mean & 6.11 & 21.59 & 33.09 & 60.79 & .1518\\
 & Top-3 Mean & 6.60 & 22.95 & 35.02 & 64.56 & .1605\\
 & LogSumExp & 5.47 & 19.70 & 31.27 & 56.43 & .1404\\
 & \textbf{Max} & \textbf{6.75} & \textbf{24.29} & \textbf{37.26} & \textbf{68.31} & \textbf{.1661}\\
\addlinespace[1pt]
Sr3D & Mean & 4.87 & 19.78 & 32.83 & 57.48 & .1394\\
 & Top-5 Mean & 5.18 & 19.94 & 33.19 & 58.32 & .1402\\
 & Top-3 Mean & 5.24 & 20.84 & 34.35 & 60.42 & .1441\\
 & LogSumExp & 5.10 & 18.93 & 32.41 & 56.44 & .1377\\
 & \textbf{Max} & \textbf{5.33} & \textbf{21.16} & \textbf{35.50} & \textbf{62.00} & \textbf{.1471}\\
\addlinespace[1pt]
SceneDepict-3D2T & Mean & 16.65 & 45.02 & 60.49 & 122.16 & .3035\\
 & Top-5 Mean & 16.02 & 43.64 & 59.03 & 118.68 & .2968\\
 & Top-3 Mean & 16.86 & 44.67 & 60.23 & 121.76 & .3060\\
 & LogSumExp & 16.09 & 43.01 & 58.87 & 117.97 & .2955\\
 & \textbf{Max} & \textbf{18.04} & \textbf{46.19} & \textbf{61.82} & \textbf{126.05} & \textbf{.3178}\\
\addlinespace[1pt]
\bottomrule
\end{tabular}
\end{table}

Max achieves the highest dataset-level Rsum across
the four reported evaluation conditions.
Top-3 Mean is the strongest aggregation-based
alternative in terms of macro-averaged Rsum,
but remains below Max.
These results support the use of the strongest
query--object correspondence as localized
scene-level retrieval evidence.

\subsection{Computational Efficiency and Scalability}
\label{app:efficiency}

\paragraph{End-to-end retrieval latency.}
We measure end-to-end retrieval latency from raw text
to the final full-gallery ranking returned to the CPU,
using preloaded models and galleries with batch size
one on RTX 3090 GPUs.
Across 14,000 query runs over 56 settings,
the mean latency is 2.278 s/query,
with a P95 latency of 4.182 s.
Eight settings are evaluated with GPU sharing.

\paragraph{Component-level profiling.}
In a separate profiling experiment on one RTX 3090,
we use batch size one, 50 warmup runs,
and 1,000 stratified queries.
Mean Qwen target generation, dual-view text encoding,
and full-gallery object scoring and fusion require
1484.48, 34.68, and 0.368 ms/query, respectively.
Their component-sum mean is 1519.53 ms/query.
Qwen successfully parses 99.3\% of the timed queries.
The component-level measurements do not represent
the complete end-to-end retrieval latency.

\paragraph{Offline preprocessing and storage.}
OneFormer3D proposal extraction, OpenShape feature
encoding, and object-bank construction take
4.11 minutes for 352 scenes with prepared inputs.
Cached object features and metadata occupy
7.32--8.87 MiB per test gallery.
Gallery-side proposals and object representations
are computed once and reused across queries.

\paragraph{Computational complexity and scalability.}
For a gallery containing $J$ scenes,
an average of $M$ retained objects per scene,
and an embedding dimension $d$,
direct object matching has a computational complexity
of $O(JMd)$ per language view.
Cached object storage also requires $O(JMd)$ space.
The benchmark test galleries contain 116--141 scenes.
Therefore, the measured object-scoring latency
should not be interpreted as evidence of the same
latency at substantially larger gallery scales.

\subsection{Aggregate Paired Query Bootstrap}

The macro paired bootstrap jointly resamples aligned query keys over
the 14 retriever--encoder configurations within each dataset and then
equally averages the four datasets.
For 10,000 samples (seed 20260729), the Rsum gain is $+18.19$ with
95\% interval $[16.71, 19.63]$.
Intervals for R@1, R@5, R@10, and MRR are $[2.45, 3.20]$,
$[6.17, 7.36]$, $[7.92, 9.25]$, and $[0.0399, 0.0478]$, respectively.
Rsum improves in all 56 individual settings.
Because ten queries share each ground-truth scene, this query bootstrap does
not model within-scene clustering and may be narrower than a scene-clustered
interval.
It also conditions on one trained checkpoint per configuration and
therefore quantifies only variation over the retained frozen predictions,
not training-seed uncertainty.

\section{Relational Queries and Proposal Coverage}
\label{app:relational-proposal-diagnostics}

\paragraph{Relational-query protocol.}
We evaluate RoMa--BERT and VSE$\infty$--BERT on the existing ScanRefer and
Sr3D test galleries. Two independent text-only passes with frozen
Qwen2.5-7B-Instruct classify queries as relational, non-relational, or
uncertain. The procedure assigns disagreements and invalid classifications
to Uncertain and uses query text without scene content or retrieval
predictions. The relational subsets contain 1,087 ScanRefer and 1,145
Sr3D queries. The deletion-eligible subsets contain 219 and 784 queries,
respectively, for which both passes identify the same removable span
without deleting target attributes.

Global denotes the frozen global retrieval baseline.
Context and Target denote fusion variants that
combine the global retrieval score with only the
context-preserving or target-focused object evidence,
respectively.
Dual combines the global score with the balanced
average of both object-evidence views.
The global retriever and Context use the original
query, whereas Target uses the extracted
target-focused phrase. The deletion conditions remove relation words
(Remove relation) or the relation--reference phrase (Remove clause) from
Context while holding Global, Target, and the validation-selected Dual
fusion weight fixed. Fixed-weight contrasts use pointwise 95\% paired
intervals from 10,000 bootstrap draws clustered by ground-truth scene.
These comparisons measure the effect of changing the Context text. Max
lifting scores individual proposals through query--object similarity.

On the automatically identified relational subsets,
both Context and Target improve RoMa--BERT over
the corresponding Global baseline.
Context achieves a higher Rsum than Target on
ScanRefer (113.98 versus 109.75),
whereas Target performs better on Sr3D
(84.89 versus 83.14).

However, the paired 95\% intervals for the Rsum
contrasts between Dual and the relation-deletion
variants include zero.
These results do not establish a statistically
significant contribution from the removed relation
phrases under the evaluated protocol.
ObjBridge matches individual object proposals
rather than explicitly modeling inter-object
spatial relations.

Detailed relational-query results are reported in
Tables~\ref{tab:relational-scanrefer-roma}--\ref{tab:relational-sr3d-vse},
with paired bootstrap contrasts in
Tables~\ref{tab:relational-bootstrap-recall}--\ref{tab:relational-bootstrap-rsum-mrr}.

\begin{table}[!htbp]
\centering
\caption{Computational efficiency of ObjBridge.
Component-level profiling and end-to-end retrieval
are measured separately.}
\label{tab:efficiency-summary}
\footnotesize
\begin{tabular}{lr}
\toprule
Metric & Value \\
\midrule
\multicolumn{2}{l}{\textit{End-to-end retrieval}} \\
Mean latency & 2.278 s/query \\
P95 latency & 4.182 s \\
Number of query runs & 14,000 \\
\midrule
\multicolumn{2}{l}{\textit{Component profiling}} \\
Target generation & 1484.48 ms \\
Dual-view text encoding & 34.68 ms \\
Object scoring and fusion & 0.368 ms \\
Component-sum latency & 1519.53 ms \\
\midrule
\multicolumn{2}{l}{\textit{Offline preprocessing}} \\
Number of scenes & 352 \\
Total preprocessing time & 4.11 min \\
Storage per test gallery & 7.32--8.87 MiB \\
\bottomrule
\end{tabular}
\end{table}

\paragraph{Proposal coverage protocol.}
We vary OneFormer3D proposal filtering in the same four settings while
holding the retriever, object encoder, text views, full gallery, and
validation-selected Dual fusion weight fixed. The threshold sweep uses
17 confidence thresholds from .10 to .99 and caps each scene at 200
proposals. The cap sweep fixes the threshold at .8 and varies the cap
from one to 200. Both sweeps require at least 200 points per proposal.
Scenes with empty proposal banks remain in the gallery. Differences and
intervals use $\tau=.8$, $K=200$ as the reference and follow the same
paired scene-bootstrap procedure.
Complete confidence-threshold and proposal-cap sweeps are reported in
Tables~\ref{tab:proposal-sweep-scanrefer-roma}--\ref{tab:proposal-sweep-sr3d-vse}.

\begin{table*}[!tp]
\centering
\begin{minipage}[t]{\columnwidth}
\centering
\caption{Relational-query and deletion results on ScanRefer / RoMa with BERT. Both regimes share the Global baseline. Dashes indicate empty subsets. $N$ is the number of queries.}
\label{tab:relational-scanrefer-roma}
\scriptsize
\setlength{\tabcolsep}{1.2pt}
\begin{tabular}{@{}llrrrrrrr@{}}
\toprule
Subset & Variant & $N$ & $\alpha$ & R@1 & R@5 & R@10 & Rsum & MRR \\
\midrule
\multicolumn{9}{@{}l}{\emph{Fixed Dual weight}} \\
Overall & Global & 1410 & 0.00 & 10.99 & 36.95 & 54.26 & 102.20 & 0.2427 \\
 & Context & 1410 & 0.81 & 14.18 & 40.50 & 57.80 & 112.48 & 0.2755 \\
 & Target & 1410 & 0.81 & 13.19 & 38.37 & 55.60 & 107.16 & 0.2608 \\
 & Dual & 1410 & 0.81 & 13.19 & 40.78 & 57.87 & 111.84 & 0.2724 \\
\addlinespace[1pt]
Relation & Global & 1087 & 0.00 & 11.41 & 37.72 & 56.39 & 105.52 & 0.2492 \\
 & Context & 1087 & 0.81 & 14.35 & 40.66 & 58.97 & 113.98 & 0.2779 \\
 & Target & 1087 & 0.81 & 13.06 & 39.65 & 57.04 & 109.75 & 0.2626 \\
 & Dual & 1087 & 0.81 & 13.06 & 41.77 & 58.88 & 113.71 & 0.2752 \\
\addlinespace[1pt]
Non-relation & Global & 17 & 0.00 & 0.00 & 11.76 & 41.18 & 52.94 & 0.1018 \\
 & Context & 17 & 0.81 & 0.00 & 29.41 & 41.18 & 70.59 & 0.1753 \\
 & Target & 17 & 0.81 & 0.00 & 23.53 & 41.18 & 64.71 & 0.1348 \\
 & Dual & 17 & 0.81 & 0.00 & 23.53 & 47.06 & 70.59 & 0.1398 \\
\addlinespace[1pt]
Uncertain & Global & 306 & 0.00 & 10.13 & 35.62 & 47.39 & 93.14 & 0.2271 \\
 & Context & 306 & 0.81 & 14.38 & 40.52 & 54.58 & 109.48 & 0.2725 \\
 & Target & 306 & 0.81 & 14.38 & 34.64 & 51.31 & 100.33 & 0.2613 \\
 & Dual & 306 & 0.81 & 14.38 & 38.24 & 54.90 & 107.52 & 0.2699 \\
\addlinespace[1pt]
\shortstack[l]{Deletion-\\eligible} & Global & 219 & 0.00 & 11.87 & 39.73 & 59.82 & 111.42 & 0.2576 \\
 & Context & 219 & 0.81 & 14.61 & 42.01 & 61.19 & 117.81 & 0.2891 \\
 & Target & 219 & 0.81 & 13.70 & 42.92 & 61.19 & 117.81 & 0.2778 \\
 & Dual & 219 & 0.81 & 14.61 & 43.84 & 61.19 & 119.63 & 0.2850 \\
 & \shortstack[l]{Remove\\relation} & 219 & 0.81 & 14.61 & 44.75 & 61.64 & 121.00 & 0.2872 \\
 & Remove clause & 219 & 0.81 & 16.89 & 44.29 & 62.10 & 123.29 & 0.2983 \\
\addlinespace[1pt]
\multicolumn{9}{@{}l}{\emph{Weights selected on validation for each variant}} \\
Overall & Context & 1410 & 0.72 & 12.34 & 40.64 & 57.66 & 110.64 & 0.2667 \\
 & Target & 1410 & 0.76 & 13.05 & 40.07 & 56.88 & 110.00 & 0.2638 \\
 & Dual & 1410 & 0.81 & 13.19 & 40.78 & 57.87 & 111.84 & 0.2724 \\
\addlinespace[1pt]
Relation & Context & 1087 & 0.72 & 12.33 & 41.40 & 59.06 & 112.79 & 0.2702 \\
 & Target & 1087 & 0.76 & 12.97 & 40.66 & 57.96 & 111.59 & 0.2660 \\
 & Dual & 1087 & 0.81 & 13.06 & 41.77 & 58.88 & 113.71 & 0.2752 \\
\addlinespace[1pt]
Non-relation & Context & 17 & 0.72 & 0.00 & 23.53 & 52.94 & 76.47 & 0.1518 \\
 & Target & 17 & 0.76 & 0.00 & 23.53 & 41.18 & 64.71 & 0.1313 \\
 & Dual & 17 & 0.81 & 0.00 & 23.53 & 47.06 & 70.59 & 0.1398 \\
\addlinespace[1pt]
Uncertain & Context & 306 & 0.72 & 13.07 & 38.89 & 52.94 & 104.90 & 0.2607 \\
 & Target & 306 & 0.76 & 14.05 & 38.89 & 53.92 & 106.86 & 0.2635 \\
 & Dual & 306 & 0.81 & 14.38 & 38.24 & 54.90 & 107.52 & 0.2699 \\
\addlinespace[1pt]
\shortstack[l]{Deletion-\\eligible} & Context & 219 & 0.72 & 13.70 & 42.47 & 62.10 & 118.26 & 0.2866 \\
 & Target & 219 & 0.76 & 14.16 & 43.38 & 61.64 & 119.18 & 0.2809 \\
 & Dual & 219 & 0.81 & 14.61 & 43.84 & 61.19 & 119.63 & 0.2850 \\
\addlinespace[1pt]
\bottomrule
\end{tabular}
\end{minipage}\hfill%
\begin{minipage}[t]{\columnwidth}
\centering
\caption{Relational-query and deletion results on ScanRefer / VSE$\infty$ with BERT. Both regimes share the Global baseline. Dashes indicate empty subsets. $N$ is the number of queries.}
\label{tab:relational-scanrefer-vse}
\scriptsize
\setlength{\tabcolsep}{1.2pt}
\begin{tabular}{@{}llrrrrrrr@{}}
\toprule
Subset & Variant & $N$ & $\alpha$ & R@1 & R@5 & R@10 & Rsum & MRR \\
\midrule
\multicolumn{9}{@{}l}{\emph{Fixed Dual weight}} \\
Overall & Global & 1410 & 0.00 & 9.01 & 30.21 & 42.34 & 81.56 & 0.1991 \\
 & Context & 1410 & 0.85 & 10.57 & 33.69 & 49.29 & 93.55 & 0.2284 \\
 & Target & 1410 & 0.85 & 11.70 & 33.62 & 46.67 & 91.99 & 0.2331 \\
 & Dual & 1410 & 0.85 & 11.49 & 34.75 & 49.01 & 95.25 & 0.2368 \\
\addlinespace[1pt]
Relation & Global & 1087 & 0.00 & 9.38 & 30.73 & 42.78 & 82.89 & 0.2038 \\
 & Context & 1087 & 0.85 & 10.40 & 33.85 & 49.95 & 94.20 & 0.2278 \\
 & Target & 1087 & 0.85 & 11.96 & 34.31 & 47.56 & 93.84 & 0.2377 \\
 & Dual & 1087 & 0.85 & 11.04 & 35.14 & 49.77 & 95.95 & 0.2364 \\
\addlinespace[1pt]
Non-relation & Global & 17 & 0.00 & 11.76 & 17.65 & 47.06 & 76.47 & 0.1936 \\
 & Context & 17 & 0.85 & 5.88 & 35.29 & 52.94 & 94.12 & 0.2112 \\
 & Target & 17 & 0.85 & 11.76 & 23.53 & 41.18 & 76.47 & 0.2201 \\
 & Dual & 17 & 0.85 & 17.65 & 35.29 & 52.94 & 105.88 & 0.2730 \\
\addlinespace[1pt]
Uncertain & Global & 306 & 0.00 & 7.52 & 29.08 & 40.52 & 77.12 & 0.1828 \\
 & Context & 306 & 0.85 & 11.44 & 33.01 & 46.73 & 91.18 & 0.2316 \\
 & Target & 306 & 0.85 & 10.78 & 31.70 & 43.79 & 86.27 & 0.2176 \\
 & Dual & 306 & 0.85 & 12.75 & 33.33 & 46.08 & 92.16 & 0.2360 \\
\addlinespace[1pt]
\shortstack[l]{Deletion-\\eligible} & Global & 219 & 0.00 & 9.13 & 28.31 & 39.27 & 76.71 & 0.1931 \\
 & Context & 219 & 0.85 & 10.50 & 37.44 & 49.77 & 97.72 & 0.2363 \\
 & Target & 219 & 0.85 & 10.50 & 34.70 & 47.95 & 93.15 & 0.2288 \\
 & Dual & 219 & 0.85 & 10.96 & 34.70 & 51.14 & 96.80 & 0.2384 \\
 & \shortstack[l]{Remove\\relation} & 219 & 0.85 & 10.50 & 35.16 & 51.14 & 96.80 & 0.2345 \\
 & Remove clause & 219 & 0.85 & 11.42 & 35.62 & 49.77 & 96.80 & 0.2407 \\
\addlinespace[1pt]
\multicolumn{9}{@{}l}{\emph{Weights selected on validation for each variant}} \\
Overall & Context & 1410 & 0.83 & 10.43 & 33.40 & 49.43 & 93.26 & 0.2272 \\
 & Target & 1410 & 0.84 & 11.84 & 33.69 & 46.81 & 92.34 & 0.2335 \\
 & Dual & 1410 & 0.85 & 11.49 & 34.75 & 49.01 & 95.25 & 0.2368 \\
\addlinespace[1pt]
Relation & Context & 1087 & 0.83 & 10.30 & 33.58 & 49.77 & 93.65 & 0.2276 \\
 & Target & 1087 & 0.84 & 11.96 & 34.50 & 47.84 & 94.30 & 0.2374 \\
 & Dual & 1087 & 0.85 & 11.04 & 35.14 & 49.77 & 95.95 & 0.2364 \\
\addlinespace[1pt]
Non-relation & Context & 17 & 0.83 & 5.88 & 35.29 & 52.94 & 94.12 & 0.2070 \\
 & Target & 17 & 0.84 & 11.76 & 23.53 & 41.18 & 76.47 & 0.2177 \\
 & Dual & 17 & 0.85 & 17.65 & 35.29 & 52.94 & 105.88 & 0.2730 \\
\addlinespace[1pt]
Uncertain & Context & 306 & 0.83 & 11.11 & 32.68 & 48.04 & 91.83 & 0.2271 \\
 & Target & 306 & 0.84 & 11.44 & 31.37 & 43.46 & 86.27 & 0.2206 \\
 & Dual & 306 & 0.85 & 12.75 & 33.33 & 46.08 & 92.16 & 0.2360 \\
\addlinespace[1pt]
\shortstack[l]{Deletion-\\eligible} & Context & 219 & 0.83 & 10.05 & 34.70 & 49.32 & 94.06 & 0.2335 \\
 & Target & 219 & 0.84 & 10.96 & 34.25 & 48.86 & 94.06 & 0.2316 \\
 & Dual & 219 & 0.85 & 10.96 & 34.70 & 51.14 & 96.80 & 0.2384 \\
\addlinespace[1pt]
\bottomrule
\end{tabular}
\end{minipage}
\end{table*}

\begin{table*}[!tp]
\centering
\begin{minipage}[t]{\columnwidth}
\centering
\caption{Relational-query and deletion results on Sr3D / RoMa with BERT. Both regimes share the Global baseline. Dashes indicate empty subsets. $N$ is the number of queries.}
\label{tab:relational-sr3d-roma}
\scriptsize
\setlength{\tabcolsep}{1.2pt}
\begin{tabular}{@{}llrrrrrrr@{}}
\toprule
Subset & Variant & $N$ & $\alpha$ & R@1 & R@5 & R@10 & Rsum & MRR \\
\midrule
\multicolumn{9}{@{}l}{\emph{Fixed Dual weight}} \\
Overall & Global & 1160 & 0.00 & 9.57 & 28.79 & 44.57 & 82.93 & 0.2010 \\
 & Context & 1160 & 0.61 & 8.97 & 28.97 & 45.17 & 83.10 & 0.1995 \\
 & Target & 1160 & 0.61 & 8.97 & 30.26 & 45.69 & 84.91 & 0.2016 \\
 & Dual & 1160 & 0.61 & 8.62 & 29.22 & 46.29 & 84.14 & 0.1984 \\
\addlinespace[1pt]
Relation & Global & 1145 & 0.00 & 9.69 & 28.65 & 44.54 & 82.88 & 0.2018 \\
 & Context & 1145 & 0.61 & 9.08 & 28.91 & 45.15 & 83.14 & 0.2001 \\
 & Target & 1145 & 0.61 & 9.08 & 30.13 & 45.68 & 84.89 & 0.2021 \\
 & Dual & 1145 & 0.61 & 8.73 & 29.17 & 46.20 & 84.10 & 0.1989 \\
\addlinespace[1pt]
Non-relation & Global & 0 & 0.00 & -- & -- & -- & -- & -- \\
 & Context & 0 & 0.61 & -- & -- & -- & -- & -- \\
 & Target & 0 & 0.61 & -- & -- & -- & -- & -- \\
 & Dual & 0 & 0.61 & -- & -- & -- & -- & -- \\
\addlinespace[1pt]
Uncertain & Global & 15 & 0.00 & 0.00 & 40.00 & 46.67 & 86.67 & 0.1442 \\
 & Context & 15 & 0.61 & 0.00 & 33.33 & 46.67 & 80.00 & 0.1548 \\
 & Target & 15 & 0.61 & 0.00 & 40.00 & 46.67 & 86.67 & 0.1602 \\
 & Dual & 15 & 0.61 & 0.00 & 33.33 & 53.33 & 86.67 & 0.1585 \\
\addlinespace[1pt]
\shortstack[l]{Deletion-\\eligible} & Global & 784 & 0.00 & 10.46 & 29.21 & 45.03 & 84.69 & 0.2080 \\
 & Context & 784 & 0.61 & 10.20 & 29.85 & 45.41 & 85.46 & 0.2081 \\
 & Target & 784 & 0.61 & 9.18 & 31.12 & 46.43 & 86.73 & 0.2045 \\
 & Dual & 784 & 0.61 & 9.44 & 29.97 & 46.94 & 86.35 & 0.2043 \\
 & \shortstack[l]{Remove\\relation} & 784 & 0.61 & 9.69 & 30.74 & 46.43 & 86.86 & 0.2076 \\
 & Remove clause & 784 & 0.61 & 9.82 & 30.23 & 46.94 & 86.99 & 0.2090 \\
\addlinespace[1pt]
\multicolumn{9}{@{}l}{\emph{Weights selected on validation for each variant}} \\
Overall & Context & 1160 & 0.36 & 8.97 & 29.14 & 45.17 & 83.28 & 0.1992 \\
 & Target & 1160 & 0.69 & 8.62 & 29.91 & 45.34 & 83.88 & 0.2016 \\
 & Dual & 1160 & 0.61 & 8.62 & 29.22 & 46.29 & 84.14 & 0.1984 \\
\addlinespace[1pt]
Relation & Context & 1145 & 0.36 & 9.08 & 29.08 & 45.15 & 83.32 & 0.1997 \\
 & Target & 1145 & 0.69 & 8.73 & 29.96 & 45.33 & 84.02 & 0.2024 \\
 & Dual & 1145 & 0.61 & 8.73 & 29.17 & 46.20 & 84.10 & 0.1989 \\
\addlinespace[1pt]
Non-relation & Context & 0 & 0.36 & -- & -- & -- & -- & -- \\
 & Target & 0 & 0.69 & -- & -- & -- & -- & -- \\
 & Dual & 0 & 0.61 & -- & -- & -- & -- & -- \\
\addlinespace[1pt]
Uncertain & Context & 15 & 0.36 & 0.00 & 33.33 & 46.67 & 80.00 & 0.1583 \\
 & Target & 15 & 0.69 & 0.00 & 26.67 & 46.67 & 73.33 & 0.1442 \\
 & Dual & 15 & 0.61 & 0.00 & 33.33 & 53.33 & 86.67 & 0.1585 \\
\addlinespace[1pt]
\shortstack[l]{Deletion-\\eligible} & Context & 784 & 0.36 & 10.20 & 29.72 & 46.05 & 85.97 & 0.2075 \\
 & Target & 784 & 0.69 & 8.55 & 31.25 & 46.05 & 85.84 & 0.2034 \\
 & Dual & 784 & 0.61 & 9.44 & 29.97 & 46.94 & 86.35 & 0.2043 \\
\addlinespace[1pt]
\bottomrule
\end{tabular}
\end{minipage}\hfill%
\begin{minipage}[t]{\columnwidth}
\centering
\caption{Relational-query and deletion results on Sr3D / VSE$\infty$ with BERT. Both regimes share the Global baseline. Dashes indicate empty subsets. $N$ is the number of queries.}
\label{tab:relational-sr3d-vse}
\scriptsize
\setlength{\tabcolsep}{1.2pt}
\begin{tabular}{@{}llrrrrrrr@{}}
\toprule
Subset & Variant & $N$ & $\alpha$ & R@1 & R@5 & R@10 & Rsum & MRR \\
\midrule
\multicolumn{9}{@{}l}{\emph{Fixed Dual weight}} \\
Overall & Global & 1160 & 0.00 & 7.76 & 23.02 & 36.81 & 67.59 & 0.1689 \\
 & Context & 1160 & 0.72 & 6.90 & 23.02 & 39.40 & 69.31 & 0.1687 \\
 & Target & 1160 & 0.72 & 7.50 & 24.57 & 39.14 & 71.21 & 0.1747 \\
 & Dual & 1160 & 0.72 & 7.67 & 24.14 & 40.09 & 71.90 & 0.1753 \\
\addlinespace[1pt]
Relation & Global & 1145 & 0.00 & 7.77 & 23.14 & 36.77 & 67.69 & 0.1692 \\
 & Context & 1145 & 0.72 & 6.99 & 23.23 & 39.39 & 69.61 & 0.1695 \\
 & Target & 1145 & 0.72 & 7.51 & 24.80 & 39.13 & 71.44 & 0.1752 \\
 & Dual & 1145 & 0.72 & 7.69 & 24.37 & 40.09 & 72.14 & 0.1758 \\
\addlinespace[1pt]
Non-relation & Global & 0 & 0.00 & -- & -- & -- & -- & -- \\
 & Context & 0 & 0.72 & -- & -- & -- & -- & -- \\
 & Target & 0 & 0.72 & -- & -- & -- & -- & -- \\
 & Dual & 0 & 0.72 & -- & -- & -- & -- & -- \\
\addlinespace[1pt]
Uncertain & Global & 15 & 0.00 & 6.67 & 13.33 & 40.00 & 60.00 & 0.1484 \\
 & Context & 15 & 0.72 & 0.00 & 6.67 & 40.00 & 46.67 & 0.1062 \\
 & Target & 15 & 0.72 & 6.67 & 6.67 & 40.00 & 53.33 & 0.1349 \\
 & Dual & 15 & 0.72 & 6.67 & 6.67 & 40.00 & 53.33 & 0.1371 \\
\addlinespace[1pt]
\shortstack[l]{Deletion-\\eligible} & Global & 784 & 0.00 & 7.14 & 22.45 & 35.71 & 65.31 & 0.1611 \\
 & Context & 784 & 0.72 & 5.87 & 22.70 & 39.03 & 67.60 & 0.1608 \\
 & Target & 784 & 0.72 & 6.76 & 25.26 & 38.90 & 70.92 & 0.1677 \\
 & Dual & 784 & 0.72 & 6.63 & 23.34 & 40.31 & 70.28 & 0.1657 \\
 & \shortstack[l]{Remove\\relation} & 784 & 0.72 & 7.14 & 24.11 & 39.41 & 70.66 & 0.1690 \\
 & Remove clause & 784 & 0.72 & 7.14 & 24.49 & 39.29 & 70.92 & 0.1715 \\
\addlinespace[1pt]
\multicolumn{9}{@{}l}{\emph{Weights selected on validation for each variant}} \\
Overall & Context & 1160 & 0.58 & 7.84 & 23.10 & 38.97 & 69.91 & 0.1720 \\
 & Target & 1160 & 0.83 & 6.98 & 24.40 & 39.05 & 70.43 & 0.1700 \\
 & Dual & 1160 & 0.72 & 7.67 & 24.14 & 40.09 & 71.90 & 0.1753 \\
\addlinespace[1pt]
Relation & Context & 1145 & 0.58 & 7.86 & 23.23 & 38.95 & 70.04 & 0.1721 \\
 & Target & 1145 & 0.83 & 6.99 & 24.54 & 39.13 & 70.66 & 0.1704 \\
 & Dual & 1145 & 0.72 & 7.69 & 24.37 & 40.09 & 72.14 & 0.1758 \\
\addlinespace[1pt]
Non-relation & Context & 0 & 0.58 & -- & -- & -- & -- & -- \\
 & Target & 0 & 0.83 & -- & -- & -- & -- & -- \\
 & Dual & 0 & 0.72 & -- & -- & -- & -- & -- \\
\addlinespace[1pt]
Uncertain & Context & 15 & 0.58 & 6.67 & 13.33 & 40.00 & 60.00 & 0.1632 \\
 & Target & 15 & 0.83 & 6.67 & 13.33 & 33.33 & 53.33 & 0.1380 \\
 & Dual & 15 & 0.72 & 6.67 & 6.67 & 40.00 & 53.33 & 0.1371 \\
\addlinespace[1pt]
\shortstack[l]{Deletion-\\eligible} & Context & 784 & 0.58 & 7.02 & 22.58 & 38.52 & 68.11 & 0.1635 \\
 & Target & 784 & 0.83 & 5.99 & 23.85 & 37.63 & 67.47 & 0.1620 \\
 & Dual & 784 & 0.72 & 6.63 & 23.34 & 40.31 & 70.28 & 0.1657 \\
\addlinespace[1pt]
\bottomrule
\end{tabular}
\end{minipage}
\end{table*}

\begin{table*}[tp]
\centering
\caption{Fixed-weight contrasts with BERT. Entries show the estimate and the pointwise 95\% paired scene-bootstrap interval. Deletion comparisons use deletion-eligible queries. All other comparisons use the relational subsets.}
\label{tab:relational-bootstrap-recall}
\footnotesize
\begin{tabular}{@{}llrrr@{}}
\toprule
Dataset / retriever & Contrast & R@1 & R@5 & R@10 \\
\midrule
ScanRefer / RoMa & Dual -- Target & +0.00 [-2.00, +1.96] & +2.12 [+0.09, +4.35] & +1.84 [+0.09, +3.62] \\
 & Dual -- Context & -1.29 [-3.38, +0.56] & +1.10 [-0.66, +2.92] & -0.09 [-1.67, +1.44] \\
 & Dual -- remove clause & -2.28 [-5.31, +0.46] & -0.46 [-4.08, +3.35] & -0.91 [-4.68, +2.62] \\
 & Dual -- remove relation & +0.00 [-1.79, +1.82] & -0.91 [-4.08, +2.09] & -0.46 [-2.04, +0.99] \\
 & Dual -- Global & +1.66 [-0.93, +4.31] & +4.05 [+1.27, +7.00] & +2.48 [-0.09, +5.00] \\
\addlinespace[2pt]
ScanRefer / VSE$\infty$ & Dual -- Target & -0.92 [-2.44, +0.64] & +0.83 [-0.82, +2.56] & +2.21 [+0.73, +3.70] \\
 & Dual -- Context & +0.64 [-0.65, +1.96] & +1.29 [-0.55, +3.12] & -0.18 [-1.92, +1.50] \\
 & Dual -- remove clause & -0.46 [-2.10, +0.98] & -0.91 [-5.03, +2.89] & +1.37 [-1.35, +4.02] \\
 & Dual -- remove relation & +0.46 [-0.96, +2.15] & -0.46 [-2.50, +1.48] & +0.00 [-2.23, +2.24] \\
 & Dual -- Global & +1.66 [-0.47, +3.83] & +4.42 [+1.77, +7.14] & +6.99 [+4.17, +9.94] \\
\addlinespace[2pt]
Sr3D / RoMa & Dual -- Target & -0.35 [-1.48, +0.61] & -0.96 [-2.28, +0.17] & +0.52 [-0.44, +1.65] \\
 & Dual -- Context & -0.35 [-1.41, +0.70] & +0.26 [-0.87, +1.39] & +1.05 [-0.17, +2.25] \\
 & Dual -- remove clause & -0.38 [-1.67, +0.76] & -0.26 [-1.61, +0.92] & +0.00 [-0.92, +0.97] \\
 & Dual -- remove relation & -0.26 [-1.33, +0.53] & -0.77 [-2.46, +0.63] & +0.51 [-0.27, +1.40] \\
 & Dual -- Global & -0.96 [-2.19, +0.09] & +0.52 [-0.96, +2.28] & +1.66 [-0.09, +3.24] \\
\addlinespace[2pt]
Sr3D / VSE$\infty$ & Dual -- Target & +0.17 [-0.78, +1.13] & -0.44 [-2.45, +1.48] & +0.96 [-0.17, +2.09] \\
 & Dual -- Context & +0.70 [-0.26, +1.83] & +1.14 [-0.35, +2.79] & +0.70 [-0.79, +2.26] \\
 & Dual -- remove clause & -0.51 [-1.66, +0.49] & -1.15 [-3.93, +1.16] & +1.02 [-0.38, +2.48] \\
 & Dual -- remove relation & -0.51 [-1.15, +0.00] & -0.77 [-1.96, +0.39] & +0.89 [-0.13, +2.11] \\
 & Dual -- Global & -0.09 [-1.49, +1.23] & +1.22 [-0.79, +3.32] & +3.32 [+1.39, +5.36] \\
\addlinespace[2pt]
\bottomrule
\end{tabular}
\end{table*}

\begin{table*}[tp]
\centering
\caption{Fixed-weight contrasts with BERT. Entries show the estimate and the pointwise 95\% paired scene-bootstrap interval. Deletion comparisons use deletion-eligible queries. All other comparisons use the relational subsets.}
\label{tab:relational-bootstrap-rsum-mrr}
\footnotesize
\begin{tabular}{@{}llrr@{}}
\toprule
Dataset / retriever & Contrast & Rsum & MRR \\
\midrule
ScanRefer / RoMa & Dual -- Target & +3.96 [+0.28, +7.67] & +0.0125 [-0.0014, +0.0263] \\
 & Dual -- Context & -0.28 [-3.62, +3.13] & -0.0027 [-0.0155, +0.0092] \\
 & Dual -- remove clause & -3.65 [-9.61, +2.23] & -0.0133 [-0.0296, +0.0014] \\
 & Dual -- remove relation & -1.37 [-5.35, +2.45] & -0.0022 [-0.0123, +0.0081] \\
 & Dual -- Global & +8.19 [+2.77, +13.70] & +0.0260 [+0.0068, +0.0457] \\
\addlinespace[2pt]
ScanRefer / VSE$\infty$ & Dual -- Target & +2.12 [-1.09, +5.36] & -0.0012 [-0.0117, +0.0094] \\
 & Dual -- Context & +1.75 [-1.49, +4.93] & +0.0087 [+0.0000, +0.0174] \\
 & Dual -- remove clause & +0.00 [-5.67, +5.56] & -0.0023 [-0.0138, +0.0087] \\
 & Dual -- remove relation & +0.00 [-3.35, +3.45] & +0.0039 [-0.0051, +0.0142] \\
 & Dual -- Global & +13.06 [+7.43, +19.03] & +0.0326 [+0.0156, +0.0502] \\
\addlinespace[2pt]
Sr3D / RoMa & Dual -- Target & -0.79 [-2.87, +1.22] & -0.0032 [-0.0100, +0.0031] \\
 & Dual -- Context & +0.96 [-1.22, +3.08] & -0.0012 [-0.0077, +0.0051] \\
 & Dual -- remove clause & -0.64 [-2.67, +1.40] & -0.0047 [-0.0119, +0.0019] \\
 & Dual -- remove relation & -0.51 [-2.53, +1.29] & -0.0033 [-0.0087, +0.0009] \\
 & Dual -- Global & +1.22 [-1.66, +4.20] & -0.0029 [-0.0108, +0.0046] \\
\addlinespace[2pt]
Sr3D / VSE$\infty$ & Dual -- Target & +0.70 [-2.02, +3.32] & +0.0006 [-0.0059, +0.0072] \\
 & Dual -- Context & +2.53 [+0.09, +5.15] & +0.0063 [-0.0005, +0.0136] \\
 & Dual -- remove clause & -0.64 [-4.15, +2.54] & -0.0058 [-0.0142, +0.0019] \\
 & Dual -- remove relation & -0.38 [-2.05, +1.37] & -0.0032 [-0.0072, +0.0006] \\
 & Dual -- Global & +4.45 [+0.52, +8.44] & +0.0066 [-0.0042, +0.0172] \\
\addlinespace[2pt]
\bottomrule
\end{tabular}
\end{table*}

\begin{table*}[!tp]
\centering
\begin{minipage}{\textwidth}
\centering
\caption{Proposal sensitivity on ScanRefer / RoMa with BERT and fixed $\alpha=0.81$. The default $\tau=.8$, $K=200$ belongs to both sweeps. Mean is the average retained proposals per scene. Empty counts scenes without proposals. $\Delta$Rsum is relative to the default, with a paired 95\% interval.}
\label{tab:proposal-sweep-scanrefer-roma}
\footnotesize
\renewcommand{\arraystretch}{0.94}
\begin{tabular}{@{}rrrrrrrrrr@{}}
\toprule
$\tau$ & $K$ & Mean & Empty & R@1 & R@5 & R@10 & Rsum & MRR & $\Delta$Rsum [95\% CI] \\
\midrule
Global & -- & -- & -- & 10.99 & 36.95 & 54.26 & 102.20 & 0.2427 & -- \\
\addlinespace[2pt]
\multicolumn{10}{@{}l}{\emph{Confidence threshold sweep}} \\
0.1 & 200 & 48.52 & 0 & 15.25 & 42.91 & 60.21 & 118.37 & 0.2892 & +6.52 [+1.70, +11.91] \\
0.2 & 200 & 30.52 & 0 & 15.04 & 43.48 & 60.07 & 118.58 & 0.2877 & +6.74 [+2.34, +11.84] \\
0.3 & 200 & 23.59 & 0 & 14.82 & 43.12 & 60.21 & 118.16 & 0.2874 & +6.31 [+1.77, +11.49] \\
0.4 & 200 & 19.80 & 0 & 14.18 & 42.62 & 60.21 & 117.02 & 0.2831 & +5.18 [+1.35, +9.50] \\
0.5 & 200 & 17.21 & 0 & 14.33 & 42.13 & 59.79 & 116.24 & 0.2841 & +4.40 [+0.85, +8.44] \\
0.55 & 200 & 16.13 & 0 & 14.26 & 42.34 & 59.50 & 116.10 & 0.2840 & +4.26 [+0.78, +8.23] \\
0.6 & 200 & 15.19 & 0 & 14.18 & 42.27 & 59.15 & 115.60 & 0.2830 & +3.76 [+0.43, +7.59] \\
0.65 & 200 & 14.30 & 0 & 14.40 & 42.48 & 59.08 & 115.96 & 0.2846 & +4.11 [+0.92, +7.80] \\
0.7 & 200 & 13.38 & 0 & 14.26 & 42.41 & 59.29 & 115.96 & 0.2845 & +4.11 [+1.28, +7.59] \\
0.75 & 200 & 12.26 & 0 & 13.83 & 41.63 & 58.37 & 113.83 & 0.2798 & +1.99 [+0.28, +3.90] \\
0.8 & 200 & 11.14 & 0 & 13.19 & 40.78 & 57.87 & 111.84 & 0.2724 & +0.00 [+0.00, +0.00] \\
0.85 & 200 & 9.94 & 0 & 12.98 & 40.64 & 57.09 & 110.71 & 0.2685 & -1.13 [-3.48, +0.92] \\
0.9 & 200 & 8.11 & 3 & 12.91 & 40.00 & 55.18 & 108.09 & 0.2636 & -3.76 [-9.01, +0.36] \\
0.925 & 200 & 6.99 & 4 & 11.63 & 39.22 & 53.48 & 104.33 & 0.2500 & -7.52 [-14.04, -1.84] \\
0.95 & 200 & 5.45 & 8 & 11.70 & 36.10 & 51.91 & 99.72 & 0.2427 & -12.13 [-19.36, -5.60] \\
0.975 & 200 & 3.65 & 16 & 11.21 & 34.68 & 49.29 & 95.18 & 0.2298 & -16.67 [-24.26, -9.43] \\
0.99 & 200 & 2.01 & 45 & 8.94 & 30.99 & 45.04 & 84.96 & 0.2045 & -26.88 [-36.03, -17.87] \\
\addlinespace[2pt]
\multicolumn{10}{@{}l}{\emph{Proposal cap sweep}} \\
0.8 & 1 & 1.00 & 0 & 9.93 & 34.54 & 48.44 & 92.91 & 0.2263 & -18.94 [-27.09, -10.99] \\
0.8 & 3 & 2.97 & 0 & 12.13 & 38.30 & 54.18 & 104.61 & 0.2546 & -7.23 [-12.98, -1.56] \\
0.8 & 5 & 4.80 & 0 & 12.84 & 40.64 & 56.38 & 109.86 & 0.2658 & -1.99 [-6.81, +2.70] \\
0.8 & 10 & 8.18 & 0 & 13.33 & 41.77 & 58.58 & 113.69 & 0.2731 & +1.84 [-0.78, +4.26] \\
0.8 & 20 & 10.46 & 0 & 13.05 & 40.64 & 58.01 & 111.70 & 0.2709 & -0.14 [-1.21, +0.64] \\
0.8 & 50 & 11.14 & 0 & 13.19 & 40.78 & 57.87 & 111.84 & 0.2724 & +0.00 [+0.00, +0.00] \\
\addlinespace[2pt]
\bottomrule
\end{tabular}
\end{minipage}
\par\medskip
\begin{minipage}{\textwidth}
\centering
\caption{Proposal sensitivity on ScanRefer / VSE$\infty$ with BERT and fixed $\alpha=0.85$. The default $\tau=.8$, $K=200$ belongs to both sweeps. Mean is the average retained proposals per scene. Empty counts scenes without proposals. $\Delta$Rsum is relative to the default, with a paired 95\% interval.}
\label{tab:proposal-sweep-scanrefer-vse}
\footnotesize
\renewcommand{\arraystretch}{0.94}
\begin{tabular}{@{}rrrrrrrrrr@{}}
\toprule
$\tau$ & $K$ & Mean & Empty & R@1 & R@5 & R@10 & Rsum & MRR & $\Delta$Rsum [95\% CI] \\
\midrule
Global & -- & -- & -- & 9.01 & 30.21 & 42.34 & 81.56 & 0.1991 & -- \\
\addlinespace[2pt]
\multicolumn{10}{@{}l}{\emph{Confidence threshold sweep}} \\
0.1 & 200 & 48.52 & 0 & 12.41 & 35.82 & 51.42 & 99.65 & 0.2486 & +4.40 [+0.50, +8.94] \\
0.2 & 200 & 30.52 & 0 & 12.34 & 35.32 & 50.64 & 98.30 & 0.2468 & +3.05 [-0.57, +7.45] \\
0.3 & 200 & 23.59 & 0 & 12.34 & 35.89 & 50.99 & 99.22 & 0.2480 & +3.97 [+0.28, +8.44] \\
0.4 & 200 & 19.80 & 0 & 12.06 & 35.67 & 50.28 & 98.01 & 0.2458 & +2.77 [-0.71, +6.95] \\
0.5 & 200 & 17.21 & 0 & 11.99 & 35.46 & 50.28 & 97.73 & 0.2440 & +2.48 [-0.71, +6.52] \\
0.55 & 200 & 16.13 & 0 & 11.91 & 36.10 & 50.35 & 98.37 & 0.2440 & +3.12 [+0.07, +6.95] \\
0.6 & 200 & 15.19 & 0 & 12.06 & 35.82 & 50.28 & 98.16 & 0.2448 & +2.91 [-0.14, +6.67] \\
0.65 & 200 & 14.30 & 0 & 11.99 & 35.74 & 50.21 & 97.94 & 0.2444 & +2.70 [-0.21, +6.38] \\
0.7 & 200 & 13.38 & 0 & 12.20 & 35.18 & 50.14 & 97.52 & 0.2451 & +2.27 [-0.28, +5.67] \\
0.75 & 200 & 12.26 & 0 & 11.99 & 35.25 & 49.43 & 96.67 & 0.2414 & +1.42 [+0.07, +2.84] \\
0.8 & 200 & 11.14 & 0 & 11.49 & 34.75 & 49.01 & 95.25 & 0.2368 & +0.00 [+0.00, +0.00] \\
0.85 & 200 & 9.94 & 0 & 11.13 & 34.75 & 48.44 & 94.33 & 0.2337 & -0.92 [-2.77, +0.85] \\
0.9 & 200 & 8.11 & 3 & 11.21 & 34.26 & 48.09 & 93.55 & 0.2302 & -1.70 [-5.11, +1.28] \\
0.925 & 200 & 6.99 & 4 & 10.14 & 33.40 & 47.66 & 91.21 & 0.2200 & -4.04 [-9.36, +0.71] \\
0.95 & 200 & 5.45 & 8 & 10.07 & 31.13 & 45.39 & 86.60 & 0.2131 & -8.65 [-14.96, -2.76] \\
0.975 & 200 & 3.65 & 16 & 9.43 & 29.22 & 42.20 & 80.85 & 0.2005 & -14.40 [-21.49, -7.52] \\
0.99 & 200 & 2.01 & 45 & 7.38 & 25.60 & 37.66 & 70.64 & 0.1735 & -24.61 [-33.55, -15.74] \\
\addlinespace[2pt]
\multicolumn{10}{@{}l}{\emph{Proposal cap sweep}} \\
0.8 & 1 & 1.00 & 0 & 8.09 & 28.30 & 40.78 & 77.16 & 0.1885 & -18.09 [-26.67, -9.36] \\
0.8 & 3 & 2.97 & 0 & 10.14 & 32.41 & 46.31 & 88.87 & 0.2191 & -6.38 [-12.06, -0.85] \\
0.8 & 5 & 4.80 & 0 & 11.56 & 33.62 & 48.23 & 93.40 & 0.2325 & -1.84 [-6.60, +2.62] \\
0.8 & 10 & 8.18 & 0 & 11.70 & 34.33 & 49.50 & 95.53 & 0.2362 & +0.28 [-1.91, +2.34] \\
0.8 & 20 & 10.46 & 0 & 11.28 & 34.75 & 49.01 & 95.04 & 0.2350 & -0.21 [-1.21, +0.64] \\
0.8 & 50 & 11.14 & 0 & 11.49 & 34.75 & 49.01 & 95.25 & 0.2368 & +0.00 [+0.00, +0.00] \\
\addlinespace[2pt]
\bottomrule
\end{tabular}
\end{minipage}
\end{table*}

\begin{table*}[!tp]
\centering
\begin{minipage}{\textwidth}
\centering
\caption{Proposal sensitivity on Sr3D / RoMa with BERT and fixed $\alpha=0.61$. The default $\tau=.8$, $K=200$ belongs to both sweeps. Mean is the average retained proposals per scene. Empty counts scenes without proposals. $\Delta$Rsum is relative to the default, with a paired 95\% interval.}
\label{tab:proposal-sweep-sr3d-roma}
\footnotesize
\renewcommand{\arraystretch}{0.94}
\begin{tabular}{@{}rrrrrrrrrr@{}}
\toprule
$\tau$ & $K$ & Mean & Empty & R@1 & R@5 & R@10 & Rsum & MRR & $\Delta$Rsum [95\% CI] \\
\midrule
Global & -- & -- & -- & 9.57 & 28.79 & 44.57 & 82.93 & 0.2010 & -- \\
\addlinespace[2pt]
\multicolumn{10}{@{}l}{\emph{Confidence threshold sweep}} \\
0.1 & 200 & 52.34 & 0 & 9.66 & 30.00 & 46.03 & 85.69 & 0.2064 & +1.55 [-0.69, +3.88] \\
0.2 & 200 & 32.34 & 0 & 9.31 & 29.74 & 46.12 & 85.17 & 0.2033 & +1.03 [-1.03, +3.19] \\
0.3 & 200 & 24.87 & 0 & 9.48 & 29.74 & 46.03 & 85.26 & 0.2038 & +1.12 [-1.03, +3.36] \\
0.4 & 200 & 20.70 & 0 & 9.40 & 29.83 & 46.03 & 85.26 & 0.2039 & +1.12 [-1.03, +3.28] \\
0.5 & 200 & 17.83 & 0 & 9.40 & 29.48 & 46.12 & 85.00 & 0.2043 & +0.86 [-1.21, +3.02] \\
0.55 & 200 & 16.65 & 0 & 9.31 & 28.97 & 46.12 & 84.40 & 0.2035 & +0.26 [-1.72, +2.33] \\
0.6 & 200 & 15.64 & 0 & 9.48 & 29.31 & 46.12 & 84.91 & 0.2038 & +0.78 [-1.29, +2.93] \\
0.65 & 200 & 14.64 & 0 & 9.31 & 29.40 & 46.03 & 84.74 & 0.2033 & +0.60 [-1.29, +2.59] \\
0.7 & 200 & 13.66 & 0 & 8.88 & 28.88 & 46.38 & 84.14 & 0.2009 & +0.00 [-1.38, +1.55] \\
0.75 & 200 & 12.41 & 0 & 8.71 & 28.62 & 45.95 & 83.28 & 0.1988 & -0.86 [-1.64, -0.17] \\
0.8 & 200 & 11.18 & 0 & 8.62 & 29.22 & 46.29 & 84.14 & 0.1984 & +0.00 [+0.00, +0.00] \\
0.85 & 200 & 9.93 & 0 & 8.62 & 29.31 & 45.78 & 83.71 & 0.1978 & -0.43 [-1.81, +0.86] \\
0.9 & 200 & 7.99 & 3 & 7.84 & 28.71 & 45.52 & 82.07 & 0.1918 & -2.07 [-4.91, +0.52] \\
0.925 & 200 & 6.85 & 4 & 7.84 & 28.45 & 45.52 & 81.81 & 0.1916 & -2.33 [-5.69, +0.86] \\
0.95 & 200 & 5.23 & 8 & 7.50 & 28.97 & 44.66 & 81.12 & 0.1905 & -3.02 [-6.81, +0.60] \\
0.975 & 200 & 3.36 & 15 & 7.16 & 28.88 & 44.48 & 80.52 & 0.1871 & -3.62 [-7.76, +0.52] \\
0.99 & 200 & 1.79 & 42 & 8.97 & 29.66 & 44.83 & 83.45 & 0.1984 & -0.69 [-6.98, +5.43] \\
\addlinespace[2pt]
\multicolumn{10}{@{}l}{\emph{Proposal cap sweep}} \\
0.8 & 1 & 1.00 & 0 & 8.19 & 29.05 & 44.57 & 81.81 & 0.1937 & -2.33 [-7.07, +2.50] \\
0.8 & 3 & 2.97 & 0 & 7.67 & 29.31 & 45.69 & 82.67 & 0.1925 & -1.47 [-4.83, +1.81] \\
0.8 & 5 & 4.80 & 0 & 8.53 & 27.93 & 45.95 & 82.41 & 0.1976 & -1.72 [-4.40, +0.78] \\
0.8 & 10 & 8.33 & 0 & 8.19 & 29.05 & 45.95 & 83.19 & 0.1967 & -0.95 [-2.93, +0.86] \\
0.8 & 20 & 10.65 & 0 & 8.36 & 29.14 & 46.38 & 83.88 & 0.1970 & -0.26 [-1.03, +0.34] \\
0.8 & 50 & 11.18 & 0 & 8.62 & 29.22 & 46.29 & 84.14 & 0.1984 & +0.00 [+0.00, +0.00] \\
\addlinespace[2pt]
\bottomrule
\end{tabular}
\end{minipage}
\par\medskip
\begin{minipage}{\textwidth}
\centering
\caption{Proposal sensitivity on Sr3D / VSE$\infty$ with BERT and fixed $\alpha=0.72$. The default $\tau=.8$, $K=200$ belongs to both sweeps. Mean is the average retained proposals per scene. Empty counts scenes without proposals. $\Delta$Rsum is relative to the default, with a paired 95\% interval.}
\label{tab:proposal-sweep-sr3d-vse}
\footnotesize
\renewcommand{\arraystretch}{0.94}
\begin{tabular}{@{}rrrrrrrrrr@{}}
\toprule
$\tau$ & $K$ & Mean & Empty & R@1 & R@5 & R@10 & Rsum & MRR & $\Delta$Rsum [95\% CI] \\
\midrule
Global & -- & -- & -- & 7.76 & 23.02 & 36.81 & 67.59 & 0.1689 & -- \\
\addlinespace[2pt]
\multicolumn{10}{@{}l}{\emph{Confidence threshold sweep}} \\
0.1 & 200 & 52.34 & 0 & 8.45 & 25.17 & 40.78 & 74.40 & 0.1814 & +2.50 [-1.03, +6.12] \\
0.2 & 200 & 32.34 & 0 & 8.19 & 25.60 & 39.91 & 73.71 & 0.1807 & +1.81 [-1.21, +5.00] \\
0.3 & 200 & 24.87 & 0 & 8.10 & 25.60 & 40.34 & 74.05 & 0.1804 & +2.16 [-0.86, +5.43] \\
0.4 & 200 & 20.70 & 0 & 8.19 & 25.95 & 40.52 & 74.66 & 0.1819 & +2.76 [-0.17, +5.95] \\
0.5 & 200 & 17.83 & 0 & 8.19 & 25.52 & 40.60 & 74.31 & 0.1809 & +2.41 [-0.26, +5.26] \\
0.55 & 200 & 16.65 & 0 & 8.02 & 25.78 & 40.78 & 74.57 & 0.1811 & +2.67 [+0.09, +5.52] \\
0.6 & 200 & 15.64 & 0 & 7.93 & 25.17 & 40.43 & 73.53 & 0.1797 & +1.64 [-0.86, +4.40] \\
0.65 & 200 & 14.64 & 0 & 8.02 & 25.17 & 40.26 & 73.45 & 0.1796 & +1.55 [-0.78, +4.22] \\
0.7 & 200 & 13.66 & 0 & 7.93 & 24.66 & 40.69 & 73.28 & 0.1778 & +1.38 [-0.60, +3.45] \\
0.75 & 200 & 12.41 & 0 & 7.93 & 24.31 & 40.26 & 72.50 & 0.1774 & +0.60 [-0.95, +2.41] \\
0.8 & 200 & 11.18 & 0 & 7.67 & 24.14 & 40.09 & 71.90 & 0.1753 & +0.00 [+0.00, +0.00] \\
0.85 & 200 & 9.93 & 0 & 7.24 & 24.48 & 40.17 & 71.90 & 0.1726 & +0.00 [-1.55, +1.55] \\
0.9 & 200 & 7.99 & 3 & 7.33 & 23.88 & 40.00 & 71.21 & 0.1724 & -0.69 [-4.48, +2.41] \\
0.925 & 200 & 6.85 & 4 & 7.24 & 23.88 & 39.14 & 70.26 & 0.1707 & -1.64 [-5.69, +1.90] \\
0.95 & 200 & 5.23 & 8 & 7.67 & 24.57 & 38.71 & 70.95 & 0.1730 & -0.95 [-6.47, +4.14] \\
0.975 & 200 & 3.36 & 15 & 7.41 & 23.53 & 37.76 & 68.71 & 0.1660 & -3.19 [-9.05, +2.50] \\
0.99 & 200 & 1.79 & 42 & 7.50 & 22.84 & 36.90 & 67.24 & 0.1665 & -4.66 [-12.16, +2.41] \\
\addlinespace[2pt]
\multicolumn{10}{@{}l}{\emph{Proposal cap sweep}} \\
0.8 & 1 & 1.00 & 0 & 6.47 & 23.53 & 38.10 & 68.10 & 0.1652 & -3.79 [-9.57, +1.90] \\
0.8 & 3 & 2.97 & 0 & 6.72 & 24.31 & 37.84 & 68.88 & 0.1653 & -3.02 [-7.07, +1.12] \\
0.8 & 5 & 4.80 & 0 & 7.24 & 23.79 & 38.19 & 69.22 & 0.1698 & -2.67 [-6.12, +0.69] \\
0.8 & 10 & 8.33 & 0 & 7.33 & 24.40 & 39.22 & 70.95 & 0.1718 & -0.95 [-4.05, +1.81] \\
0.8 & 20 & 10.65 & 0 & 7.59 & 24.31 & 39.40 & 71.29 & 0.1746 & -0.60 [-1.47, +0.09] \\
0.8 & 50 & 11.18 & 0 & 7.67 & 24.14 & 40.09 & 71.90 & 0.1753 & +0.00 [+0.00, +0.00] \\
\addlinespace[2pt]
\bottomrule
\end{tabular}
\end{minipage}
\end{table*}

\bibliography{aaai2027}

\end{document}